\documentclass[11pt,a4paper]{article}

\usepackage[left=2.5cm,right=2.5cm,top=2.7cm,bottom=2.7cm]{geometry}
\usepackage[T1]{fontenc}
\usepackage[utf8]{inputenc}
\usepackage{lmodern}
\usepackage{amsmath,amssymb}
\usepackage{graphicx}
\usepackage{tikz}
\usetikzlibrary{arrows.meta,positioning,shapes.geometric,calc,fit,backgrounds,patterns}
\usepackage{pgfplots}
\pgfplotsset{compat=1.18}
\usepackage{booktabs}
\usepackage{multirow}
\usepackage{array}
\usepackage{makecell}
\usepackage{float}
\usepackage{placeins}
\usepackage{caption}
\usepackage{enumitem}
\setlist{nosep,leftmargin=2em}
\usepackage{microtype}
\usepackage{xcolor}
\usepackage{algorithm}
\usepackage{algpseudocode}
\floatname{algorithm}{Algorithm}
\usepackage[numbers,sort&compress]{natbib}
\usepackage[colorlinks=true,linkcolor=black,citecolor=black,urlcolor=blue!55!black]{hyperref}
\usepackage{url}

\definecolor{ink}{HTML}{22303C}
\definecolor{slate}{HTML}{4A6572}
\definecolor{mist}{HTML}{E9EEF1}
\definecolor{teal}{HTML}{6E8F8C}
\definecolor{sand}{HTML}{C9B79C}
\definecolor{alert}{HTML}{B23A48}

\newcommand{\nTotal}{999}
\newcommand{\nPatients}{338}
\newcommand{\nFolds}{5}
\newcommand{\nSeeds}{2}
\newcommand{\nUnits}{40}
\newcommand{\nEpochs}{100}
\newcommand{\batchSize}{16}
\newcommand{\baseLR}{$3\times10^{-4}$}

\newcommand{\diceMF}{0.8257}
\newcommand{\diceMFSD}{0.0042}
\newcommand{\hdMF}{28.4}
\newcommand{\hdMFSD}{3.0}

\newcommand{\diceUNet}{0.8108}
\newcommand{\diceUNetSD}{0.0076}
\newcommand{\hdUNet}{88.4}
\newcommand{\hdUNetSD}{14.2}

\newcommand{\diceSeg}{0.8207}
\newcommand{\diceSegSD}{0.0058}
\newcommand{\hdSeg}{59.5}
\newcommand{\hdSegSD}{7.2}

\newcommand{\diceAtt}{0.8179}
\newcommand{\diceAttSD}{0.0049}
\newcommand{\hdAtt}{54.3}
\newcommand{\hdAttSD}{6.8}

\newcommand{\diffDiceUNet}{+0.0149}
\newcommand{\diffLoDiceUNet}{+0.012}
\newcommand{\diffHiDiceUNet}{+0.018}
\newcommand{\pTDiceUNet}{8.7e-06}
\newcommand{\pWDiceUNet}{2.0e-03}
\newcommand{\diffDiceSeg}{+0.0050}
\newcommand{\diffLoDiceSeg}{+0.004}
\newcommand{\diffHiDiceSeg}{+0.006}
\newcommand{\pTDiceSeg}{4.3e-05}
\newcommand{\pWDiceSeg}{2.0e-03}
\newcommand{\diffDiceAtt}{+0.0078}
\newcommand{\diffLoDiceAtt}{+0.007}
\newcommand{\diffHiDiceAtt}{+0.009}
\newcommand{\pTDiceAtt}{2.8e-07}
\newcommand{\pWDiceAtt}{2.0e-03}
\newcommand{\diffHDUNet}{-59.9951}
\newcommand{\diffLoHDUNet}{-68.739}
\newcommand{\diffHiHDUNet}{-51.251}
\newcommand{\pTHDUNet}{2.9e-07}
\newcommand{\pWHDUNet}{2.0e-03}
\newcommand{\diffHDSeg}{-31.0832}
\newcommand{\diffLoHDSeg}{-34.920}
\newcommand{\diffHiHDSeg}{-27.246}
\newcommand{\pTHDSeg}{6.9e-08}
\newcommand{\pWHDSeg}{2.0e-03}
\newcommand{\diffHDAtt}{-25.8306}
\newcommand{\diffLoHDAtt}{-30.431}
\newcommand{\diffHiHDAtt}{-21.231}
\newcommand{\pTHDAtt}{1.6e-06}
\newcommand{\pWHDAtt}{2.0e-03}

\newcommand{\qwkFixedMF}{0.134}
\newcommand{\qwkCalMF}{0.480}
\newcommand{\accCalMF}{0.512}
\newcommand{\accFixedMF}{0.108}
\newcommand{\qwkFixedUNet}{0.114}
\newcommand{\qwkCalUNet}{0.435}
\newcommand{\accCalUNet}{0.466}

\newcommand{\qwkFixedSeg}{0.127}
\newcommand{\qwkCalSeg}{0.494}
\newcommand{\accCalSeg}{0.533}

\newcommand{\qwkFixedAtt}{0.127}
\newcommand{\qwkCalAtt}{0.514}
\newcommand{\accCalAtt}{0.505}

\newcommand{\diffClinSeg}{-0.014}
\newcommand{\pClinTSeg}{0.48}

\newcommand{\diffClinAtt}{-0.034}
\newcommand{\pClinTAtt}{0.27}

\newcommand{\instFMF}{0.258}
\newcommand{\cntErrMF}{5.73}
\newcommand{\dropErrMF}{0.046}

\newcommand{\instFUNet}{0.160}
\newcommand{\cntErrUNet}{6.51}
\newcommand{\dropErrUNet}{0.070}

\newcommand{\instFSeg}{0.260}
\newcommand{\cntErrSeg}{5.35}
\newcommand{\dropErrSeg}{0.049}

\newcommand{\instFAtt}{0.261}
\newcommand{\cntErrAtt}{5.10}
\newcommand{\dropErrAtt}{0.046}

\newcommand{\diceExtMF}{0.6190}

\newcommand{\hdExtMF}{41.6}
\newcommand{\diffExtMF}{-0.207}
\newcommand{\diceExtUNet}{0.6006}

\newcommand{\hdExtUNet}{42.3}
\newcommand{\diffExtUNet}{-0.210}
\newcommand{\diceExtSeg}{0.6147}

\newcommand{\hdExtSeg}{56.7}
\newcommand{\diffExtSeg}{-0.206}
\newcommand{\diceExtAtt}{0.6108}

\newcommand{\hdExtAtt}{64.0}
\newcommand{\diffExtAtt}{-0.207}

\newcommand{\assdMF}{5.5}
\newcommand{\stratHDMFQA}{22.1}
\newcommand{\stratHDMFQB}{21.2}
\newcommand{\stratHDMFQC}{21.0}
\newcommand{\stratHDMFQD}{20.2}
\newcommand{\assdUNet}{13.1}
\newcommand{\stratHDUNetQA}{17.7}
\newcommand{\stratHDUNetQB}{19.2}
\newcommand{\stratHDUNetQC}{23.3}
\newcommand{\stratHDUNetQD}{48.6}
\newcommand{\assdSeg}{8.0}
\newcommand{\stratHDSegQA}{21.0}
\newcommand{\stratHDSegQB}{20.9}
\newcommand{\stratHDSegQC}{20.1}
\newcommand{\stratHDSegQD}{23.7}
\newcommand{\assdAtt}{7.2}
\newcommand{\stratHDAttQA}{20.5}
\newcommand{\stratHDAttQB}{19.9}
\newcommand{\stratHDAttQC}{20.1}
\newcommand{\stratHDAttQD}{23.0}

\newcommand{\auditCeilAcc}{69.9}

\newcommand{\auditRoundAcc}{100.0}

\newcommand{\auditClassZeroSpan}{42.8}
\newcommand{\auditRaterABias}{-0.071}
\newcommand{\auditRaterAMean}{0.787}
\newcommand{\auditRaterBBias}{+0.325}
\newcommand{\auditRaterBMean}{1.183}

\newcommand{\raterICCSingle}{0.647}
\newcommand{\raterICC}{0.917}

\newcommand{\humanCeilMax}{0.6359}

\newcommand{\qwkLadZero}{0.5090}
\newcommand{\accLadZero}{0.5361}
\newcommand{\fOneLadZero}{0.4682}
\newcommand{\qwkLadOne}{0.5937}
\newcommand{\accLadOne}{0.6205}
\newcommand{\fOneLadOne}{0.4884}
\newcommand{\qwkLadTwo}{0.7291}
\newcommand{\accLadTwo}{0.7349}
\newcommand{\fOneLadTwo}{0.6570}
\newcommand{\qwkLadThree}{0.7185}
\newcommand{\accLadThree}{0.7380}
\newcommand{\fOneLadThree}{0.6359}
\newcommand{\qwkLadFour}{0.7250}
\newcommand{\accLadFour}{0.7319}
\newcommand{\fOneLadFour}{0.6388}
\newcommand{\qwkLadMeanZero}{0.5621}

\newcommand{\qwkLadMeanTwo}{0.6585}

\newcommand{\dLadTotal}{+0.220}
\newcommand{\dLadDec}{+0.084}

\newcommand{\dLadFeat}{+0.136}

\newcommand{\dLadSoft}{-0.010}
\newcommand{\ciLadSoftLo}{-0.043}
\newcommand{\ciLadSoftHi}{+0.021}

\newcommand{\humanQWK}{0.600}

\newcommand{\majorityAcc}{0.612}

\newcommand{\qwkAritaImg}{0.123}
\newcommand{\qwkCalImg}{0.482}

\newcommand{\qwkOracleImgGT}{0.490}
\newcommand{\qwkOracleImgPred}{0.538}
\newcommand{\qwkOraclePatGT}{0.536}
\newcommand{\qwkOraclePatPred}{0.619}
\newcommand{\oracleThrImgA}{59.2}
\newcommand{\oracleThrImgB}{68.6}
\newcommand{\oracleThrImgC}{78.3}
\newcommand{\oracleThrPatA}{58.7}
\newcommand{\oracleThrPatB}{71.5}
\newcommand{\oracleThrPatC}{78.6}

\newcommand{\aritaRlossMin}{38.0}
\newcommand{\aritaRlossMax}{88.9}
\newcommand{\aritaGtQwk}{0.123}
\newcommand{\aritaGtGradeTwo}{613}
\newcommand{\aritaGtGradeThree}{386}

\newcommand{\spearmanGtExpert}{0.48}
\newcommand{\spearmanPredExpert}{0.53}
\newcommand{\spearmanPredGt}{0.81}
\newcommand{\rlossMaePredGt}{4.34}

\newcommand{\qwkLadZeroArita}{0.119}
\newcommand{\dLadCal}{+0.390}

\newcommand{\flipNImg}{999}
\newcommand{\flipNRows}{33277}
\newcommand{\flipErodeOne}{31.6}
\newcommand{\flipErodeTwo}{73.5}
\newcommand{\flipErodeFive}{94.3}
\newcommand{\flipErodeTen}{94.3}
\newcommand{\flipDilateTwo}{50.8}
\newcommand{\flipLocalErodeTwo}{18.3}
\newcommand{\flipLocalErodeTen}{59.9}
\newcommand{\flipBreak}{1.9}
\newcommand{\flipDropOne}{85.9}
\newcommand{\flipDropThree}{94.1}
\newcommand{\flipDropRoiQuarter}{56.2}
\newcommand{\drErodeOne}{3.42}
\newcommand{\drErodeTwo}{7.81}
\newcommand{\drDropOne}{15.00}
\newcommand{\drBreak}{0.22}
\newcommand{\equivPxMean}{0.35}
\newcommand{\equivPxPninety}{2.07}

\newcommand{\archSpreadEquivPx}{0.42}

\newcommand{\decNSamples}{7992}
\newcommand{\decFlipRate}{39.3}
\newcommand{\decMedianAbsErr}{4.26}
\newcommand{\decFlipMedianAbsErr}{7.39}
\newcommand{\decFlipMedianGap}{2.32}
\newcommand{\decShareGapLeMedianErr}{75.9}
\newcommand{\decShareGapLeTwo}{32.1}
\newcommand{\decPowerHalf}{21.4}
\newcommand{\decPowerQuarter}{10.7}
\newcommand{\decPowerThreeQuarter}{31.2}

\newcommand{\corrNRuns}{40}
\newcommand{\corrDropoutErr}{-0.83}
\newcommand{\corrAssd}{-0.73}
\newcommand{\corrCldice}{0.71}
\newcommand{\corrHd}{-0.69}
\newcommand{\corrInstF}{0.67}
\newcommand{\corrDice}{0.56}
\newcommand{\corrCntErr}{-0.54}

\newcommand{\runTotalHours}{32.7}
\newcommand{\runUnits}{40}
\newcommand{\runMinMF}{31}
\newcommand{\runMinUNet}{21}
\newcommand{\runMinSeg}{74}
\newcommand{\runMinAtt}{70}
\newcommand{\runThroughput}{38}
\newcommand{\runThroughputLo}{16.3}
\newcommand{\runThroughputHi}{74.3}

\providecommand{\dalPass}{\textcolor{teal}{\textbf{PASS}}}
\providecommand{\dalFail}{\textcolor{alert}{\textbf{FAIL}}}
\IfFileExists{data/dal_results.tex}{
\newcommand{\dalBaseQwk}{0.696}
\newcommand{\dalBaseDice}{0.8258}
\newcommand{\dalBaseFlip}{34.7}
\newcommand{\dalBaseMae}{4.61}

\newcommand{\dalBoneQwk}{0.677}
\newcommand{\dalBoneDelta}{-0.019}
\newcommand{\dalBoneCiLo}{-0.045}
\newcommand{\dalBoneCiHi}{+0.007}
\newcommand{\dalBoneDice}{0.8204}
\newcommand{\dalBoneDiceDelta}{-0.0054}
\newcommand{\dalBoneFlip}{35.7}
\newcommand{\dalBoneFlipDelta}{+1.0}
\newcommand{\dalBoneMae}{4.71}

\newcommand{\dalBoneCone}{\dalFail}
\newcommand{\dalBoneCtwo}{\dalFail}
\newcommand{\dalBoneCthree}{\dalFail}

\newcommand{\dalBtwoQwk}{0.708}
\newcommand{\dalBtwoDelta}{+0.012}
\newcommand{\dalBtwoCiLo}{-0.009}
\newcommand{\dalBtwoCiHi}{+0.032}
\newcommand{\dalBtwoDice}{0.8240}
\newcommand{\dalBtwoDiceDelta}{-0.0019}
\newcommand{\dalBtwoFlip}{33.3}
\newcommand{\dalBtwoFlipDelta}{-1.4}
\newcommand{\dalBtwoMae}{4.60}

\newcommand{\dalBtwoCone}{\dalFail}
\newcommand{\dalBtwoCtwo}{\dalPass}
\newcommand{\dalBtwoCthree}{\dalFail}

\newcommand{\dalBthreeQwk}{0.684}
\newcommand{\dalBthreeDelta}{-0.012}
\newcommand{\dalBthreeCiLo}{-0.041}
\newcommand{\dalBthreeCiHi}{+0.015}
\newcommand{\dalBthreeDice}{0.8187}
\newcommand{\dalBthreeDiceDelta}{-0.0071}
\newcommand{\dalBthreeFlip}{36.2}
\newcommand{\dalBthreeFlipDelta}{+1.5}
\newcommand{\dalBthreeMae}{4.84}

\newcommand{\dalBthreeCone}{\dalFail}
\newcommand{\dalBthreeCtwo}{\dalFail}
\newcommand{\dalBthreeCthree}{\dalFail}

\newcommand{\dalNGroups}{3}
\newcommand{\dalVerdict}{H0 not rejected}
}{}

\title{\large\bfseries Boundary Accuracy Does Not Predict Grading Correctness:
A Controlled Error-Injection Study, Metric Audit and Pre-Registered Verdict on
Meibomian Gland Segmentation}
\author{Koshun Huang\\[2pt]
\small School of Medical Imaging, North Sichuan Medical College,\\
\small Nanchong, Sichuan, China\\[1pt]
\small \texttt{2720356281@qq.com}\quad
\href{https://orcid.org/0009-0006-1226-8145}{ORCID: 0009-0006-1226-8145}}
\date{}

\begin{document}
\maketitle

\begin{abstract}
\noindent
\textbf{Background.}
Meibomian gland dysfunction (MGD) is diagnosed by grading gland dropout on infrared
meibography, and deep segmentation models are reported almost exclusively with
Dice/IoU. The field has never systematically answered one question:
\textbf{does a better segmentation metric actually change the clinical grade?}
We address it on MGD-1K (\nTotal{} images from \nPatients{} patients) in three
layers --- what to measure, where the bottleneck is, and whether it can be trained
away --- each answered with a falsifiable test.

\noindent
\textbf{Methods.}
We train four architectures (our stride-4 high-resolution fusion decoder MGD-Former,
plus UNet, AttentionUNet and SegResNet) under a \emph{patient-level} \nFolds-fold,
\nSeeds-seed protocol, giving \nUnits{} independent runs, all compared in
(fold, seed)-paired fashion. On top of this we run four analyses that need no new
data: (i) an \emph{in-sample oracle} bound for the single-scalar channel;
(ii) 17 controlled perturbations applied to \flipNImg{} ground-truth masks
(\flipNRows{} trials) to measure the \textbf{grade-flip rate} of each error class;
(iii) cross-run rank correlation between seven segmentation metrics and decision
correctness over \corrNRuns{} runs; and (iv) a power analysis of error scaling,
together with a pre-registered test of a \textbf{decision-aware loss}
(three groups, 30 runs in total).

\noindent
\textbf{Results.}
(1) \textbf{The single-scalar channel has a hard ceiling}: even with perfect masks
and cut-points fitted to optimality on the same data, QWK reaches only
\qwkOracleImgGT{} (image level) / \qwkOraclePatGT{} (patient level).
(2) \textbf{Boundary errors are almost never lethal; topological errors are}:
breaking one gland through its middle flips \flipBreak\% of cases ($R_{\text{loss}}$
moves by only \drBreak{} pp), whereas dropping one gland flips \flipDropOne\%; real
model error corresponds to an equivalent uniform boundary displacement of only
\archSpreadEquivPx{} px.
(3) \textbf{Dice is the weakest model-selection metric}: its Spearman correlation
with decision QWK is \corrDice, behind dropout-ratio error (\corrDropoutErr), ASSD
(\corrAssd) and clDice (\corrCldice).
(4) \textbf{The decision-aware loss misses the pre-registered threshold}: the only
group whose effects all point the right way (margin hinge) achieves $\Delta$QWK
$=$ \dalBtwoDelta{} (CI [\dalBtwoCiLo, \dalBtwoCiHi], crossing zero) and a flip-rate
change of \dalBtwoFlipDelta{} pp, both under a third of what the criteria demand;
the other two groups move in the opposite direction.

\noindent
\textbf{Conclusions.}
Four independent lines of evidence --- an upper bound, controlled error injection, a
metric audit and a training intervention --- \textbf{converge on one conclusion}: the
bottleneck for clinical translation in MGD lies not in pixel-level accuracy, not in
reference-standard noise, and not in training technique, but in
\textbf{compressing multiple morphological observations into one scalar and then
thresholding it}. We therefore recommend selecting models by dropout-ratio error or
clDice, always reporting the flip rate, and building review triggers on signals
other than cut-point distance. All \nUnits{} training artifacts are released so that
every claim can be re-checked.

\vspace{0.6em}
\end{abstract}

\newpage

\section{Introduction}\label{sec:intro}

Meibomian gland dysfunction (MGD) is the leading cause of evaporative dry eye
\cite{nelson2011definition,tomlinson2011diagnosis}. Clinical reading relies on
the proportion of gland dropout visible on infrared meibography and assigns an
ordinal Meiboscore of 0--3 \cite{pult2012noncontact,arita2008noncontact}. The
reading is strongly reader-dependent: agreement between two experts on the same
images is far lower than commonly assumed, and imaging characteristics differ
substantially across devices (LipiView, Keratograph, Sirius).

Over the past five years deep learning has been applied to meibomian gland
segmentation repeatedly
\cite{setu2021deep,wang2019deep,yu2022automatic,lin2021automatic,liang2024exploring,yu2025quantitative},
with Dice rising from roughly 0.7 to above 0.8. Taken together, however, these
works sidestep three issues.

\paragraph{Issue 1: the unit of evaluation is the image, not the patient.}
In public datasets such as MGD-1K \cite{saha2022automated}, a patient typically
contributes two to four images (upper/lower eyelid $\times$ left/right eye) that
share anatomy and acquisition conditions. Bootstrapping or testing at the image
level therefore under-estimates confidence intervals and over-estimates
significance. In MGD-1K, \nTotal{} images come from only \nPatients{} patients:
treating images as independent inflates the effective sample size roughly
three-fold.

\paragraph{Issue 2: Dice dominates, and it does not measure what the decision
needs.}
Dice is an area-based measure: a gland predicted as two pieces with a narrow gap
keeps almost the same area, hence almost the same Dice --- yet clinically it
means the gland is broken, precisely the morphological change that Meiboscore
reading cares about. We quantify this at the decision level: on \flipNImg{}
ground-truth masks, cutting one gland in half moves $R_{\text{loss}}$ by only
\drBreak{} percentage points and flips the grade in only \flipBreak\% of the
cases, whereas deleting one gland flips \flipDropOne\%. \textbf{Errors of the
same magnitude therefore differ about 45-fold in clinical consequence, while
Dice gives both almost the same score} (\S\ref{sec:errorflip}). More directly:
across \corrNRuns{} independent training runs, Dice is the worst of seven
metrics at predicting whether the grade is correct ($\rho = \corrDice$), below
dropout-ratio error, ASSD and clDice (\S\ref{sec:metriccorr}). \textbf{The
field's primary model-selection metric is the one least tied to the clinical
endpoint.}

\paragraph{Issue 3: good segmentation is not good grading --- and a new loss
does not rescue it.}
Mapping a segmentation mask to Meiboscore requires one further step, from a
continuous dropout ratio to an ordinal grade. In most work this step uses
hard-coded thresholds that were never calibrated on data. We measure the
consequence: with the uncalibrated fixed thresholds, QWK against expert grading
is around 0.13, and on ground-truth masks the channel is already structurally
unreachable ($R_{\text{loss}}$ never falls below 33.3\%, so the first two Arita
cut-points never fire, \S\ref{sec:clinical}). Refitting the thresholds on the
validation set raises QWK to about \qwkCalMF{}, still below the majority-class
baseline. The decisive step is \S\ref{sec:ceiling}: \textbf{even given perfect
masks and cut-points fitted to optimality on the same data, the ceiling of this
``one scalar summary $+$ three cut-points'' channel is only
\qwkOraclePatGT{}}. The problem is therefore not that the cut-points are
mis-tuned, but that \emph{the channel itself is too narrow}.

One is then tempted to write the grade flip directly into the training
objective. We ran three decision-aware losses against a pre-registered criterion
(30 additional runs, \S\ref{sec:dalresults}): the only arm whose three effect
directions all pointed the right way --- the margin-hinge arm --- reached
$\Delta$QWK $= $\dalBtwoDelta{} with a confidence interval spanning zero, less
than one third of the required effect, and the other two arms moved in opposite
directions. \textbf{This negative result pins the bottleneck at the level of
scalar summarisation and ordinal decision, not at the level of training
tricks.}

\subsection{Contributions}

\begin{enumerate}[leftmargin=1.6em]
\item \textbf{A decoder that actually fuses at $1/4$ resolution.} A common
implementation downsamples all four encoder stages to $1/32$ before summing
features, which erases fine structure before any cross-scale interaction can
occur. We use a top-down FPN
($1/32 \rightarrow 1/16 \rightarrow 1/8 \rightarrow 1/4$) with the prediction
head at $1/4$ resolution. The parameter count is the same as the downsampled
variant; HD95 drops by \diffHDSeg{} px (two- to three-fold) relative to the
strongest baseline.

\item \textbf{A patient-level, multi-baseline, paired benchmark.} Patient-wise
fold assignment, \nFolds{} folds $\times$ \nSeeds{} seeds $\times$ 4
architectures $=$ \nUnits{} independent runs; every cross-architecture
comparison is paired by (fold, seed) with both paired $t$-tests and Wilcoxon
signed-rank tests plus 95\% confidence intervals.

\item \textbf{Treating the reference standard as an object of study.} We
recompute the MGD-1K expert score sheet and obtain an inter-reader ceiling of
QWK $=$ \humanQWK; we further find that the documented aggregation rule does not
reproduce the released labels (\S\ref{sec:audit}). This is not our main claim,
but it bounds how much any grading metric can be interpreted.

\item \textbf{A ladder that localises the bottleneck.} We do not merely report
that grading fails; we decompose it into three independently testable layers ---
summarisation, labels, decision. On identical prediction masks, replacing the
fixed cut-point with an ordinal head and marginal-matching decisions raises
patient-level QWK from \qwkLadZero{} to \qwkLadTwo, whereas explicitly modelling
reader noise adds \dLadSoft{} (not significant). The bottleneck is therefore
\emph{how morphology is summarised and how the ordinal decision is made} ---
neither segmentation quality nor label noise.

\item \textbf{A ``flip surgery'' that converts error into clinical consequence.}
On \flipNImg{} perfect ground-truth masks we run \flipNRows{} morphological
perturbation trials, recomputing $R_{\text{loss}}$ and the grade after each one,
thereby translating any pixel-level error into a \emph{grade-flip probability}.
Two directly usable consequences follow: breaking one gland is worth only
\flipBreak\% of a flip while deleting one is worth \flipDropOne\%; and over the
whole test set, scaling the dropout-ratio error by $k$ predicts the flip rate
exactly ($k = 1.00/0.75/0.50/0.25/0.00 \rightarrow 39.3/31.2/21.4/10.7/0\%$,
\S\ref{sec:errorflip}, \S\ref{sec:power}).

\item \textbf{A pre-registered verdict on decision-aware losses (a negative
result).} We wrote the grade flip into the training objective and ran
\dalNGroups{} arms (30 additional runs, \S\ref{sec:dalresults}) against three
criteria fixed before the runs
($\Delta$QWK $\geq 0.030$ with a CI excluding zero, Dice drop $\leq 0.005$,
flip-rate drop $\geq 5$\,pp). The verdict is \dalVerdict: the only arm whose
directions all pointed the right way --- the margin-hinge arm --- reached
$\Delta$QWK $= $\dalBtwoDelta{} (CI $[$\dalBtwoCiLo{}, $\dalBtwoCiHi{}]$), less
than one third of the required effect, and all three arms left the dropout-ratio
MAE at 4.6--4.8\,pp versus \dalBaseMae\,pp for the baseline. \textbf{The loss
did not change the precision of the dropout-ratio estimate; it can reorder which
images flip, not reduce how many flip.}

\item \textbf{Honest negative and cross-device evidence.} Three results argue
against the ``segmentation is all you need'' narrative: grading accuracy below
the majority-class baseline, no advantage in instance-level F1
(\instFMF{} vs \instFSeg), and a uniform cross-device Dice drop of about 0.21
that is independent of architecture.
\end{enumerate}

We claim neither across-the-board superiority nor that our loss works. We claim a
\textbf{localisation that can be falsified point by point}: \textbf{on this task
the link between boundary accuracy and grading correctness is close to
unusable --- breaking one gland carries 1/45 the clinical consequence of deleting
one, Dice is the weakest of seven metrics at predicting decision correctness, and
writing the grade flip directly into the loss still does not move the precision
of the dropout-ratio estimate ($\Delta$QWK $= $\dalBtwoDelta{}, CI spanning
zero)}. If that reading holds, the line of work that selects models by Dice and
improves them by re-tuning cut-points is near its return limit, and the room that
remains is in \textbf{how morphology is summarised} and \textbf{how the ordinal
decision is taken} --- which no larger network fixes.

\section{Related Work}\label{sec:related}

\subsection{Meibomian gland segmentation}

Early approaches used thresholding and morphological operators and were
subsequently replaced by fully convolutional networks. SETU et al.\
\cite{setu2021deep} and WANG et al.\ \cite{wang2019deep} applied UNet-style
models to gland region segmentation; later work introduced dense
connections \cite{zhang2022density}, multi-scale attention
\cite{lin2021automatic} and stronger backbones \cite{liang2024exploring}.
Recent studies address quantitative morphology \cite{yu2025quantitative} and
multi-centre generalisation \cite{li2025multicenter}; some merge segmentation
and grading into a single multi-task objective with unsupervised domain
adaptation for cross-device shift \cite{adamnet2026}; the instance-level route
uses Mask R-CNN-style frameworks to emit gland instances together with
morphometric descriptors \cite{maskrcnn2025bspc}. On the deployment side,
OASIS \cite{oasis2025} chains annotation, segmentation and Pult grading into one
interactive tool.

What these works share is a Dice/IoU-centric evaluation on a held-out split or
a single cross-validation run, with the image as the unit of analysis.
\textbf{Patient-level splitting itself is not our contribution}:
Ophthalmology Science 2023 already split by patient identifier on 1616 images
from 282 subjects \cite{ophthsci2023}. What we add at the protocol level is
three things: (i) a \emph{paired} comparison of four architectures across
multiple random seeds; (ii) boundary error reported separately from the clinical
endpoint; and (iii) the release of all training artifacts (per-image metrics,
predicted masks, configuration snapshots) so that every comparison can be
rechecked.

\subsection{Segmentation backbones}

UNet \cite{ronneberger2015unet} remains the default baseline in medical
segmentation; AttentionUNet \cite{oktay2018attention} adds attention gates on
skip connections; SegResNet builds an encoder--decoder from residual blocks and
has proven robust across challenges \cite{isensee2021nnunet}. Transformer
backbones (SegFormer \cite{segformer}, Swin-UNet \cite{swinunet}, TransUNet
\cite{transunet}) improve global modelling, but high-resolution decoding remains
the bottleneck.

Tiling is a non-trivial confounder: recent work attributes stitching artifacts to
normalisation layers and proposes both detection metrics and alternative
normalisations \cite{buglakova2025tiling}. We independently reproduce the
magnitude of this effect: \textbf{with identical weights, changing only the tile
height moves Dice from 0.370 (128) to 0.655 (512), a span of 27 points} --- far
larger than the gap between our four architectures (below 1.5 points).
Cross-paper Dice comparisons therefore reflect preprocessing and tiling at least
as much as method. We fix the tile size and all other preprocessing, and compare
architectures only within one protocol.

\subsection{Ordinal grading and agreement}

Meiboscore is ordinal and is commonly evaluated with quadratic weighted kappa
(QWK). QWK depends strongly on class distribution and label quality: under
imbalance and a noisy reference standard, a model with almost no discriminative
power can still obtain a moderate QWK. We therefore report accuracy, confusion
matrices and an explicit comparison against the majority-class baseline rather
than QWK alone.

Fusing image embeddings with gland morphometry (area, length, width, tortuosity)
for automated grading has been reported to reach roughly 78\% five-level
accuracy on MGD-1K \cite{yesilirmak2025morphology}; a mask-free cross-device
route (MGD-1k $\rightarrow$ CAMG) has been described in a preprint
\cite{topopult2026}. Both show that \textbf{morphometric features are not our
novelty}. Our question is not whether to use them, but why the current pipeline
lets only one scalar through --- a decomposition that these works do not
quantify (\S\ref{sec:bottleneck}).

\subsection{Uncertainty of the reference standard}

Multi-reader studies consistently find that the ``gold standard'' in medical
imaging carries appreciable noise, and that the rule used to aggregate multiple
readings materially affects downstream metrics \cite{geissler2024structure}.
Common uncertainty estimators include Monte-Carlo dropout \cite{mcdropout} and
deep ensembles \cite{deepensembles}; a recent preprint \cite{maganti2026uncertainty}
argues for separating the estimator from the deferral policy, and we cite it as
a preprint only, never as the basis of a conclusion. We introduce no new
uncertainty method; instead we audit the reproducibility of the reference
standard itself (\S\ref{sec:audit}) so that readers can judge the interpretive
boundary of our grading metrics.

\subsection{Evaluation metrics for clinical endpoints}\label{sec:evalmetrics}

The clinical value of a segmentation model ultimately depends on whether it changes
the clinical conclusion, yet evaluation practice in this field has long stayed with
geometric similarity. Recent work has begun to challenge this. In a physician-blind
test on cardiac auto-segmentation, the correlation between Dice/MSD/HD95 and
physician satisfaction was shown to be \emph{illusory} --- closer geometry does not
imply a more acceptable contour. In coronary and retinal segmentation, authors have
proposed bifurcation connectedness, endpoint connectivity, or agreement with the
downstream clinical decision as primary endpoints, repeatedly observing that
``Dice moves very little while the clinical conclusion moves a lot''. Related work
at MICCAI 2026 likewise argues for shifting from \emph{average accuracy} to
\emph{reliability under rare failure modes}.

These works converge on one conclusion: \textbf{geometric similarity is necessary
but not sufficient}. To our knowledge, however, \textbf{no work on meibomian glands
has quantified this down to ``which geometric error changes which grade''}.
\S\ref{sec:errorflip}--\S\ref{sec:power} of this paper is precisely a controlled
experiment in that gap: perturbations of ground-truth masks connect geometric error
directly to clinical consequence, and yield computable replacement metrics (flip
rate, equivalent boundary error, decision QWK).

This subsection also explains why we \textbf{do not} claim a better Dice: at the
decision level of this task the link between Dice and the clinical conclusion is too
weak to be used for model selection (\S\ref{sec:metriccorr},
\S\ref{sec:dicemisleading}).

\subsection{What this paper does not claim}\label{sec:scope}

To avoid over-reading the increment, we state four things this paper does
\emph{not} claim:

\begin{enumerate}[leftmargin=1.6em]
\item joint segmentation-and-grading modelling is novel --- this is covered by
\cite{adamnet2026};
\item a methodological contribution to cross-device adaptation --- mask-free
adaptation has been reported \cite{topopult2026}, and our CAMG experiment is a
\emph{lower bound on generalisation}, not a method;
\item morphometric features for grading are novel --- this was done
systematically by \cite{yesilirmak2025morphology};
\item patient-level splitting is novel --- \cite{ophthsci2023} already split by
patient identifier.
\end{enumerate}

What we do claim is the \textbf{decision layer}: holding the predicted masks
fixed, we decompose the step from continuous dropout ratio to grade into a
summarisation layer, a label layer and a decision layer, and quantify the
contribution and the ceiling of each (\S\ref{sec:bottleneck}). That
decomposition is orthogonal to the works above and is the only part of this
paper that cannot be replaced by them.

\section{Method}\label{sec:method}

\subsection{Architecture}

Given a single-channel infrared image $I\in\mathbb{R}^{H\times W}$, the model
predicts two sets of per-pixel logits: gland (main task) and eyelid margin
(auxiliary). The encoder is the MiT-B2 backbone of SegFormer \cite{segformer}
with strides $4,8,16,32$ and channel widths $64,128,320,512$.

\begin{figure}[htbp]
\centering
\begin{tikzpicture}[
  node distance=4mm,
  box/.style={draw=slate!55, fill=mist, rounded corners=2pt, minimum height=7.5mm,
              minimum width=17mm, align=center, font=\scriptsize, inner sep=2pt},
  enc/.style={box, fill=teal!12},
  dec/.style={box, fill=sand!25},
  head/.style={box, fill=alert!10},
  arrow/.style={-{Latex[length=1.6mm]}, draw=slate!70, line width=0.5pt},
  lbl/.style={font=\tiny, text=slate}
]
\node[box] (in) {input\\$1\times H\times W$};
\node[enc, right=of in] (e1) {Stage-1\\$64\times\frac{H}{4}$};
\node[enc, right=of e1] (e2) {Stage-2\\$128\times\frac{H}{8}$};
\node[enc, right=of e2] (e3) {Stage-3\\$320\times\frac{H}{16}$};
\node[enc, right=of e3] (e4) {Stage-4\\$512\times\frac{H}{32}$};

\node[dec, below=9mm of e4] (f4) {FPN $1/32$};
\node[dec, below=9mm of e3] (f3) {FPN $1/16$};
\node[dec, below=9mm of e2] (f2) {FPN $1/8$};
\node[dec, below=9mm of e1] (f1) {FPN $1/4$};

\node[head, below=9mm of f1] (g) {gland head};
\node[head, below=9mm of f2] (ey) {eyelid head};
\node[head, right=of f1, xshift=2mm] (aux) {3 aux heads\\$1/4,1/8,1/16$};

\draw[arrow] (in) -- (e1);
\draw[arrow] (e1) -- (e2);
\draw[arrow] (e2) -- (e3);
\draw[arrow] (e3) -- (e4);
\draw[arrow] (e4) -- (f4);
\draw[arrow] (e3) -- (f3);
\draw[arrow] (e2) -- (f2);
\draw[arrow] (e1) -- (f1);
\draw[arrow] (f4) -- node[lbl, right]{$\oplus$} (f3);
\draw[arrow] (f3) -- node[lbl, right]{$\oplus$} (f2);
\draw[arrow] (f2) -- node[lbl, right]{$\oplus$} (f1);
\draw[arrow] (f1) -- (g);
\draw[arrow] (f2.south) -- (ey.north);
\draw[arrow, dashed] (f1) -- (aux);
\draw[arrow, dashed] (f2.east) -- ++(3mm,0) |- (aux.west);
\end{tikzpicture}
\caption{Network. The four encoder stages are projected by $1\times1$ convolutions
and fused top-down from $1/32$ to $1/4$ (each level is upsampled to the
corresponding encoder resolution before summation). The main head operates at
$1/4$ resolution and a final $4\times$ upsampling returns to the input size.
Dashed arrows: three deep-supervision heads attached at $1/4$, $1/8$ and $1/16$.}
\label{fig:arch}
\end{figure}
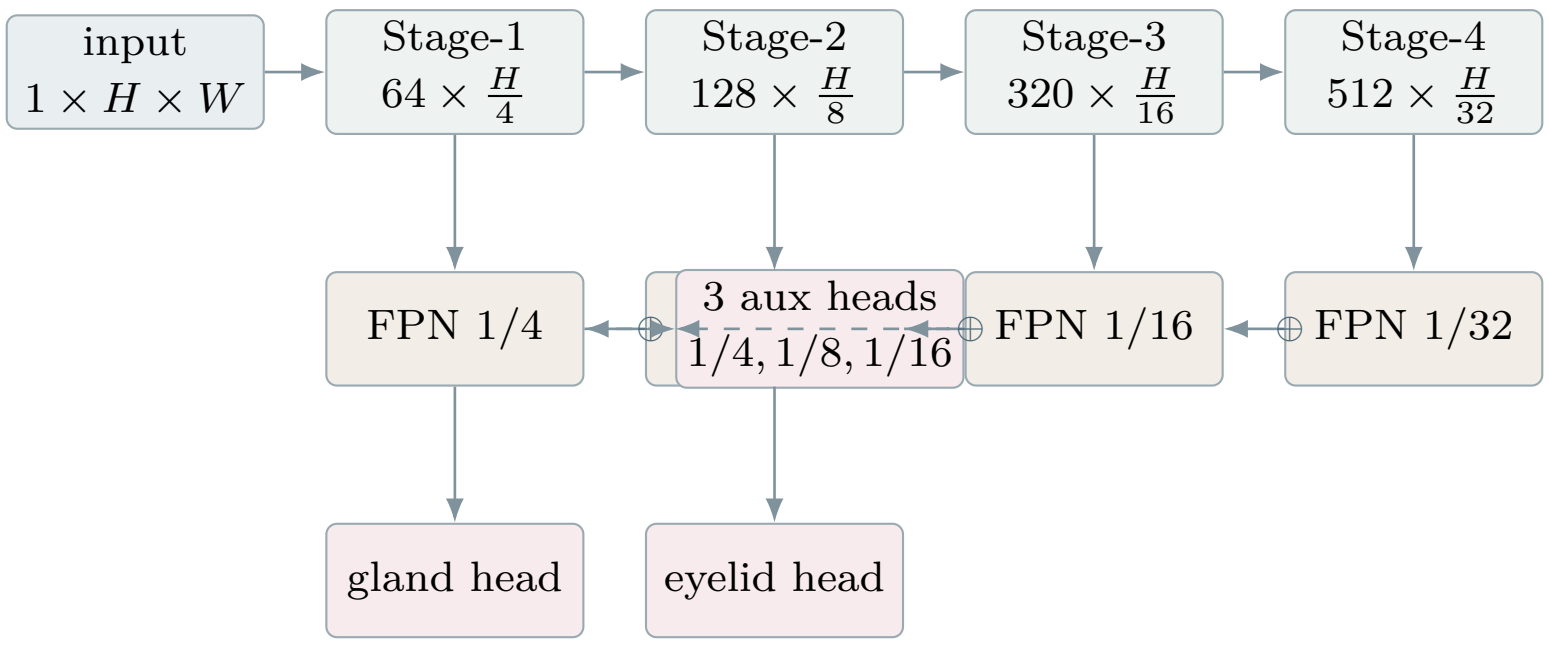

\paragraph{Why fusion must happen at $1/4$.}
A common implementation downsamples all four stages to $1/32$, sums them, and
upsamples once. This performs every cross-scale interaction at the coarsest
resolution, so fine structure --- narrow inter-gland gaps, the jagged border of
a dropout region --- is already averaged away. We instead use a top-down FPN:
\begin{equation}
F_4 = P_4,\qquad
F_{\ell} = P_{\ell} + \mathrm{Up}\big(F_{\ell+1}\big),\quad \ell=3,2,1,
\end{equation}
where $P_\ell$ is the $1\times1$ projection of stage $\ell$ and $\mathrm{Up}$ is
bilinear upsampling. All fusion weights, and the head, live at $1/4$ resolution.
The parameter count equals that of the downsampled variant (both consist of the
same $1\times1$ and $3\times3$ convolutions); the only difference is where
features interact. \S\ref{sec:hd} quantifies the consequence: Dice is almost
unchanged, HD95 differs two- to three-fold.

\subsection{Dual task and deep supervision}

Gland and eyelid share the encoder. With main logits $z_g$ and auxiliary logits
$z_e$, the total loss is
\begin{equation}
\begin{split}
\mathcal{L} = {}& \mathcal{L}_{\text{dice+bce}}(z_g, y_g)
+ \lambda_e\,\mathcal{L}_{\text{dice+bce}}(z_e, y_e)
+ \lambda_o\,\overline{\sigma(z_g)\,(1-y_e)} \\
& + \lambda_c\,\mathcal{L}_{\text{clDice}}(z_g, y_g)
+ \sum_{s\in\{4,8,16\}} \lambda_s\,\mathcal{L}_{\text{dice+bce}}\big(z_g^{(s)}, y_g\big),
\end{split}
\end{equation}
where the third term penalises gland probability outside the eyelid ROI,
$\lambda_e=0.25$, $\lambda_o=0.2$, $\lambda_s=0.4$, and $\lambda_c$ ramps
linearly to $0.2$ over the first 10\% of epochs. The clDice term penalises
centre-line breaks, directly matching the clinical concern of gland continuity.

\subsection{Training protocol}

\paragraph{Augmentation.}
Tile crop ($384\times768$) $\rightarrow$ \emph{horizontal-only} flip ($p=0.5$)
$\rightarrow$ rotation $\pm10^\circ$ ($p=0.5$) $\rightarrow$ scale
$0.85$--$1.20$ ($p=0.5$) $\rightarrow$ multi-scale $0.75$--$1.25$ ($p=0.3$)
$\rightarrow$ gamma ($0.7$--$1.5$, $p=0.3$) / Gaussian noise ($p=0.2$) /
Gaussian blur ($p=0.2$). \textbf{Vertical flipping is disabled}: upper and lower
eyelid glands run in opposite directions, so a vertical flip creates an
anatomically impossible sample. Masks use nearest-neighbour interpolation with an
assertion that they stay binary.

\paragraph{Optimisation.}
AdamW, learning rate \baseLR, cosine decay to $3\times10^{-6}$, weight decay
$10^{-4}$, batch size \batchSize, \nEpochs{} epochs, AMP, NCHW memory layout.
Validation runs every two epochs (forced on the last), and the best weights are
selected by validation Dice.

\paragraph{Weight averaging.}
Evaluation and checkpointing use exponential moving average (EMA) weights. The
decay must be set from the \emph{total number of steps}: with 37 steps per epoch
and \nEpochs{} epochs we use $\text{decay}=0.99$ (effective horizon about 100
steps). This deserves an explicit note --- reusing $0.999$ (horizon about 1000
steps) leaves the EMA weights near initialisation for the entire run, which
presents as validation Dice stuck at zero while training Dice rises normally.

\paragraph{Pretraining.}
All models are \emph{randomly initialised}; no ImageNet or medical pretrained
weights are loaded. This is deliberate: pretraining benefit is the hardest
confounder in cross-paper comparison, and switching it off for every model lets
architectural differences be attributed to structure alone.

\subsection{Decision-aware loss}\label{sec:dal}
\label{sec:preregister}

The power analysis of \S\ref{sec:power} yields a counter-intuitive conclusion: flip
rate is nearly linear in the \emph{absolute} error of $R_{\text{loss}}$, and driving
the flip rate from \decFlipRate\% to 10\% requires cutting the error to a quarter ---
far beyond the spread across the four architectures (an equivalent boundary
displacement of \archSpreadEquivPx{} px). \textbf{Continuing to optimise MAE is a
dead end.}

The definition of a flip points elsewhere: \textbf{a flip depends only on whether
prediction and ground truth fall on the same side of a cut-point, not on how large
the error is}. A model with large MAE that never crosses in the wrong direction can
have a low flip rate. The right objective is therefore not ``reduce the error'' but
``\textbf{reduce the amplitude of the wrong-side crossing}''.

We implement two forms; both fit the cut-points on the \emph{training} set only,
never on validation or test.

\paragraph{A differentiable soft $R_{\text{loss}}$.}
Replacing the binary mask with a probability map gives a continuous quantity with the
same definition as the clinical \texttt{r\_loss}:
\begin{equation}
\hat R_{\text{loss}} = \left(1 - \frac{\sum_{p} \sigma(z_p)\, m_p}{\sum_p m_p}\right)\times 100,
\end{equation}
where $z_p$ are gland-channel logits and $m_p$ is the eyelid ROI mask. The term is
differentiable per pixel, so the gradient of ``how much the dropout ratio moved''
flows directly back into segmentation.

\paragraph{The margin hinge $\mathcal{L}_{\text{hinge}}$.}
For each cut-point $\tau_k$ the loss penalises only wrong-side crossings, in
proportion to how far the prediction has crossed:
\begin{equation}
\mathcal{L}_{\text{hinge}} = \frac{1}{100K}\sum_{k=1}^{K}
\begin{cases}
\mathrm{relu}\big(\hat R - \tau_k + b\big), & R_{\text{gt}} < \tau_k,\\[2pt]
\mathrm{relu}\big(\tau_k - \hat R + b\big), & R_{\text{gt}} \ge \tau_k,
\end{cases}
\end{equation}
where $b$ is the margin band. \textbf{Dividing by 100 is essential}: $R_{\text{loss}}$
is in percentage points (0--100) while the base loss (Dice+BCE) lives on a 0--1 scale;
without normalisation the hinge is 20--30 times larger than the base loss, so even
$\lambda=0.2$ crushes segmentation convergence (measured: training Dice only 0.27
after two epochs, where 0.61 is normal). Normalised, the two terms are comparable and
$\lambda$ becomes a genuine weight.

\paragraph{Sample-level weighting (weighted sampling).}
\decShareGapLeTwo\% of the training set has $R_{\text{loss}}$ within $\pm2$ percentage
points of a cut-point, so their grade is sensitive to any small error; the rest can be
wrong in almost any way without flipping. Weighting by
$w=\exp(-\tfrac12 (g/\sigma)^2)$ (with $g$ the distance to the nearest cut-point),
normalised to mean 1, we perform \textbf{weighted sampling}: decision-sensitive samples
are drawn more often at the same total budget.

We use weighted sampling rather than a weighted loss because computing the loss
per sample splits the batch into 16 forward passes, dropping throughput from 41.4 to
28.9 samples/s (30\% slower, five extra hours over 30 runs). Weighted sampling changes
the same thing mathematically --- which samples contribute how much gradient --- at
zero extra cost.

\paragraph{Why tiling is a valid place to optimise.}
Training uses random $384\times768$ tiles while the clinical $R_{\text{loss}}$ is
computed over the whole image. We verified the relation separately (999 images
$\times$ 16 random tiles): tile $R_{\text{loss}}$ correlates with full-image
$R_{\text{loss}}$ at Pearson 0.819 and Spearman 0.811, no degenerate 0\%/100\% tiles
appear, and the within-image standard deviation of tiles has a median of 5.3
percentage points. A tile-level hinge therefore optimises a quantity \emph{aligned}
with the full-image decision, not a fictitious target.

\paragraph{Three safeguards.}
First, the hinge is warmed up exactly like clDice: early models cannot segment, and
applying the hinge immediately would let the crossing penalty dominate and destroy
basic convergence. Second, sample weights have a floor (1\% of the mean) so that
extreme distances cannot underflow to zero and remove a sample entirely. Third, the
cut-points are fitted \emph{once} on the training set and then frozen --- otherwise
they would chase the model's current ability and lose their meaning as a clinical
definition.

\subsection{Clinical endpoint calibration}\label{sec:calib-method}

Mapping a mask to Meiboscore requires turning the continuous dropout ratio
$r\in[0,100]$ (fraction of the eyelid ROI classified as gland dropout) into an
ordinal grade. The engineering default uses fixed thresholds
$\{\theta_1,\theta_2,\theta_3\}$; \S\ref{sec:clinical} shows these were never
calibrated. The calibration procedure is:

\begin{enumerate}[leftmargin=1.6em]
\item collect per-image $r$ and expert labels on the \emph{validation} set
(MGD-1K six readings aggregated by rounding, \S\ref{sec:audit});
\item grid-search three cut points over the range of $r$ to maximise QWK,
\[
\hat\theta = \arg\max_{\theta}\;
\mathrm{QWK}\big(\text{bin}_\theta(r),\,y\big);
\]
\item apply $\hat\theta$ \emph{unchanged} to the test set, which never
participates in the search.
\end{enumerate}

\noindent
The binding constraint is ``fit on validation, apply to test''. Without it the
reported grading performance would be inflated by information leakage. Every
clinical number in this paper obeys this constraint.

\section{Experimental Setup}\label{sec:setup}

\subsection{Data}

\paragraph{MGD-1K \cite{saha2022automated} (internal train/test).}
\nTotal{} infrared images from \nPatients{} patients acquired with LipiView II,
covering upper and lower eyelids, each with a gland mask and a tarsal (eyelid)
mask. Six readings (2 readers $\times$ 3 rounds) form the clinical reference
standard. After excluding ungradable images and duplicate records, \nTotal{}
image--mask triplets remain usable.

\paragraph{An honest note on the patient count.}
The MGD-1K documentation reports \textbf{320 subjects}, whereas de-duplicating the
numeric study identifier in the filenames yields \textbf{\nPatients{} entities}.
We cannot verify the difference (18) from the public material. If some subjects
contributed multiple study identifiers, our patient-level split would
\emph{underestimate} leakage. This is the least verified assumption in the paper,
and we state it explicitly rather than omit it (\S\ref{sec:limits}).

\paragraph{CAMG \cite{li2025multicenter} (external, zero-shot).}
96 publicly released samples (the paper reports 1114; the public release
contains 100, of which 96 are complete triplets), acquired with Keratograph 5M,
a paediatric/adolescent cohort (4--18 years), \emph{upper eyelid only},
$888\times414$. Relative to MGD-1K this introduces three simultaneous shifts:
device, age group and eyelid side. No fine-tuning and no threshold adjustment
are applied during transfer.

\paragraph{Preprocessing.}
Grayscale $\rightarrow$ CLAHE
(\texttt{equalize\_\allowbreak adapthist} from \texttt{skimage.exposure},
\texttt{clip\_limit}$=0.02$ as a
relative value, equivalent to \texttt{clipLimit}$\approx2.0$ in the OpenCV
convention) $\rightarrow$ short-side resize to 640 with centre crop/pad to
$640\times1280$. Both conventions are given because the two libraries define the
clip parameter on different scales; quoting only one number lets a reproducer
apply a completely different contrast enhancement. Parameters are identical at
training and inference: they are the premise of the preprocessing cache and of
the pixel-level consistency check (\texttt{atol}$=10^{-6}$).

\subsection{Split protocol}

Patient-wise 5-fold cross-validation: all images of a patient fall in exactly one
fold. Within each fold, one fold is test (never used for any decision), the next
is validation (model selection and threshold fitting), and the remaining three
are training. Fold sizes are 597--601 training, 198--201 validation and
198--201 test images.

Each fold uses \nSeeds{} random seeds (42 and 1337), giving
\nFolds$\times$\nSeeds$\times$4 $=$ \nUnits{} independent runs. Seeds affect only
initialisation, data order and augmentation sampling; the fold partition itself
is deterministic (deterministic ordering of patient keys followed by a
fixed-seed shuffle). Two of the \nUnits{} runs were interrupted and resumed from
a full checkpoint (recorded in the \texttt{attempts} field of every run), and
both completed the full \nEpochs{} epochs after resumption.

\subsection{Compared methods}

\begin{itemize}[leftmargin=1.6em]
\item \textbf{UNet} \cite{ronneberger2015unet}: five-level encoder with channels
$64$--$1024$, InstanceNorm, PReLU, two residual units, dropout 0.1. 26.0M
parameters.
\item \textbf{AttentionUNet} \cite{oktay2018attention}: attention gates on skip
connections, BatchNorm. 31.4M parameters.
\item \textbf{SegResNet} (MONAI): residual encoder--decoder, 6.3M parameters,
\texttt{init\_filters}$=32$, default block configuration without tuning.
\item \textbf{MGD-Former} (ours): as in \S\ref{sec:method}, 24.9M parameters.
\end{itemize}

\noindent
All four use an \emph{identical} training protocol: learning rate
$3\times10^{-4}$, \nEpochs{} epochs, batch size 16, the same augmentation chain,
EMA with $\text{decay}=0.99$, and the same loss weights. The only difference is
the architecture itself. This point matters: giving a baseline a smaller learning
rate or fewer epochs would manufacture a ``our method is better'' result out of a
training-budget difference. We verified this in a pilot --- UNet at
$\text{lr}=10^{-4}$ still had training Dice 0.73 with an unsaturated curve at
epoch 100, rising to 0.82 at $3\times10^{-4}$.

\subsection{Metrics}

\paragraph{Segmentation (patient-level).}
Dice, HD95 (95th percentile symmetric Hausdorff distance, pixels) and ASSD.
Point estimates are image-level means (comparable with the literature); the 95\%
confidence interval uses a \textbf{patient-level cluster bootstrap} --- resample
patients with replacement, then take all images belonging to the sampled
patients. Paired tests follow the same logic: images are first averaged within
patient, then paired. Every metric is reported with both $n$ (images) and
$n_{\text{patients}}$. Treating 3--4 images of one patient as independent
evidence is the most common source of pseudo-replication in this field.

\paragraph{Clinical grading.}
QWK (quadratic weighted kappa), accuracy, confusion matrix, and an explicit
comparison with the trivial majority-class baseline. The inter-reader ceiling is
reported separately (\S\ref{sec:audit}). \textbf{Mind the reference frame}: the
image-level majority baseline is \majorityAcc{} ($611/999$), whereas the
patient-level (worst-quadrant) baseline is $188/338=0.556$. The two are not
interchangeable, so Tables~\ref{tab:clinical} and~\ref{tab:ladder} each state
their own reference frame.

\paragraph{Instance level.}
Gland instances are extracted as 8-connected components (minimum area 16 px) and
matched by Hungarian assignment at IoU $>0.5$, yielding instance F1, count error
and dropout-ratio error. These are included to test whether area-based metrics
mask structural errors.

\subsection{Statistics}

Cross-architecture comparisons are paired by (fold, seed): the two models in a
cell see exactly the same training and test images and share the initialisation
seed, the only difference being the architecture. For each metric we report the
paired mean difference, a 95\% confidence interval
($1.96\times\mathrm{SD}/\sqrt{n}$), and $p$-values from a paired $t$-test and a
Wilcoxon signed-rank test. With $n=10$ the smallest attainable two-sided
Wilcoxon $p$ is $1.95\times10^{-3}$; when all ten pairs point the same way the
value saturates at that number, which is evidence of a consistent effect rather
than a coincidence.

\subsection{Inference protocol}\label{sec:inference}

\textbf{This subsection specifies the inference configuration that produced every
number in Table~\ref{tab:main}; without it the table cannot be reproduced.}

All test-set evaluations use one configuration: tile $384\times768$, overlap
$0.25$, probability threshold $0.7$, and $\mathbf{8\times}$ \textbf{test-time
augmentation (TTA)} --- four scales $\{0.875, 1.0, 1.125, 1.25\}$ $\times$ two
flips (identity, horizontal), with per-view probabilities averaged before
thresholding. Vertical flipping is excluded, consistent with training
augmentation (\S\ref{sec:method}). TTA and tile size are identical across
architectures, so they do not confound the comparison; however, \textbf{the
absolute values are not directly comparable with work that does not use TTA}.

\subsection{Implementation}

PyTorch 2.5.1 with CUDA 12.1 on a single RTX 4080 SUPER (32\,GB). At tile
$384\times768$ and batch 16, throughput is \runThroughput{} samples/s
(\runThroughputLo--\runThroughputHi; the spread across runs comes from validation
frequency and cache hits). \textbf{Wall-clock time per run varies widely across
architectures}: MGD-Former \runMinMF{} min, UNet \runMinUNet{} min, SegResNet
\runMinSeg{} min, AttentionUNet \runMinAtt{} min (all \nEpochs{} epochs,
including validation and evaluation). All \runUnits{} runs plus their test
evaluations took \runTotalHours{} hours. SegResNet has only 6.3M parameters yet
is the slowest: the MONAI implementation is not operator-fused for this task and
its residual depth costs more per-sample memory round-trips. Cost therefore
cannot be extrapolated linearly from parameter count.

\paragraph{Reproducibility.}
Each run writes a full configuration snapshot, dependency versions, git commit
and dirty flag, data and split signatures, per-epoch metrics, per-image metrics,
prediction masks and staged timings. Every number in this manuscript is produced
by \texttt{tools/gen\_results\_tex.py} from those artifacts; there is no manual
transcription step.

\section{Results}\label{sec:results}

\subsection{Segmentation performance}

Table~\ref{tab:main} reports the patient-level main results; each cell
aggregates the ten runs (\nFolds{} folds $\times$ \nSeeds{} seeds) for that
architecture.

\begin{table}[htbp]
\centering
\small
\begin{tabular}{lcccc}
\toprule
Method & Dice $\uparrow$ & HD95 (px) $\downarrow$ & ASSD (px) $\downarrow$ & Params (M) \\
\midrule
UNet\cite{ronneberger2015unet}         & \diceUNet{} $\pm$ \diceUNetSD & \hdUNet{} $\pm$ \hdUNetSD & \assdUNet{} & 26.0 \\
AttentionUNet\cite{oktay2018attention} & \diceAtt{} $\pm$ \diceAttSD   & \hdAtt{} $\pm$ \hdAttSD   & \assdAtt{}  & 31.4 \\
SegResNet                              & \diceSeg{} $\pm$ \diceSegSD   & \hdSeg{} $\pm$ \hdSegSD   & \assdSeg{}  & 6.3 \\
\midrule
\textbf{MGD-Former (ours)}             & \textbf{\diceMF{} $\pm$ \diceMFSD} & \textbf{\hdMF{} $\pm$ \hdMFSD} & \assdMF{} & 24.9 \\
\bottomrule
\end{tabular}
\caption{Patient-level segmentation results (mean $\pm$ SD, $n=10$). Best values
in bold. Dice differs by less than 1.5 points across the four models; HD95
differs two- to three-fold.}
\label{tab:main}
\end{table}

Three observations. First, \textbf{Dice is close to saturation}: the spread from
\diceUNet{} to \diceMF{} is under 0.015, an interval in which Dice can no longer
discriminate structural differences --- it correlates with total gland area, and
all four models estimate area well. Second, \textbf{HD95 does separate them}:
\hdMF{} px against \hdUNet{}, a three-fold gap, and Fig.~\ref{fig:hd} shows this
is not an outlier effect --- the ten MGD-Former runs all fall in 25--33 px while
all ten UNet runs exceed 70 px. Third, \textbf{parameter efficiency does not
conflict with accuracy}: SegResNet ranks second with only 6.3M parameters, so
parameter count is not the bottleneck; MGD-Former's 24.9M parameters buy boundary
precision rather than lower overall error.

\begin{figure}[htbp]
\centering
\begin{tikzpicture}
\begin{axis}[
  width=0.94\linewidth, height=5.4cm,
  ybar=0pt, bar width=0pt,
  ymin=10, ymax=120,
  ylabel={HD95 (px)}, ylabel style={font=\small},
  symbolic x coords={MF,Seg,Att,UNet}, xtick=data,
  xticklabels={MGD-Former,SegResNet,AttentionUNet,UNet},
  xticklabel style={font=\small, rotate=0, align=center},
  ymajorgrids, grid style={mist}, axis line style={slate!40},
  tick style={slate!60}, enlarge x limits=0.16,
  legend style={draw=none, font=\scriptsize, at={(0.5,1.02)}, anchor=south, legend columns=4},
]
\addplot[only marks, mark=*, mark size=1.5pt, color=teal!70] coordinates {(MF,23.4) (MF,25.3) (MF,26.8) (MF,26.8) (MF,26.9) (MF,29.6) (MF,29.8) (MF,31.0) (MF,31.8) (MF,32.7)};
\addplot[only marks, mark=*, mark size=1.5pt, color=slate!70] coordinates {(Seg,47.6) (Seg,51.1) (Seg,56.2) (Seg,56.7) (Seg,58.4) (Seg,59.7) (Seg,60.4) (Seg,67.9) (Seg,68.4) (Seg,68.7)};
\addplot[only marks, mark=*, mark size=1.5pt, color=sand!70] coordinates {(Att,44.6) (Att,49.2) (Att,50.7) (Att,50.7) (Att,51.4) (Att,54.0) (Att,55.6) (Att,56.6) (Att,61.3) (Att,68.5)};
\addplot[only marks, mark=*, mark size=1.5pt, color=alert!70] coordinates {(UNet,68.9) (UNet,78.4) (UNet,79.4) (UNet,80.6) (UNet,83.6) (UNet,90.9) (UNet,91.8) (UNet,93.9) (UNet,95.9) (UNet,120.9)};
\addplot[only marks, mark=diamond*, mark size=3.4pt, color=teal] coordinates {(MF,28.4)};
\addplot[sharp plot, color=teal, line width=0.9pt] coordinates {(MF,27.4) (MF,29.4)};
\addplot[only marks, mark=diamond*, mark size=3.4pt, color=slate] coordinates {(Seg,59.5)};
\addplot[sharp plot, color=slate, line width=0.9pt] coordinates {(Seg,58.5) (Seg,60.5)};
\addplot[only marks, mark=diamond*, mark size=3.4pt, color=sand] coordinates {(Att,54.3)};
\addplot[sharp plot, color=sand, line width=0.9pt] coordinates {(Att,53.3) (Att,55.3)};
\addplot[only marks, mark=diamond*, mark size=3.4pt, color=alert] coordinates {(UNet,88.4)};
\addplot[sharp plot, color=alert, line width=0.9pt] coordinates {(UNet,87.4) (UNet,89.4)};
\end{axis}
\end{tikzpicture}
\caption{Per-run HD95 distribution (one dot per complete training run, diamond =
mean, bar = $\pm1$ px). The four distributions barely overlap: a three-fold gap
remains between our model and the strongest baseline.}
\label{fig:hd}
\end{figure}
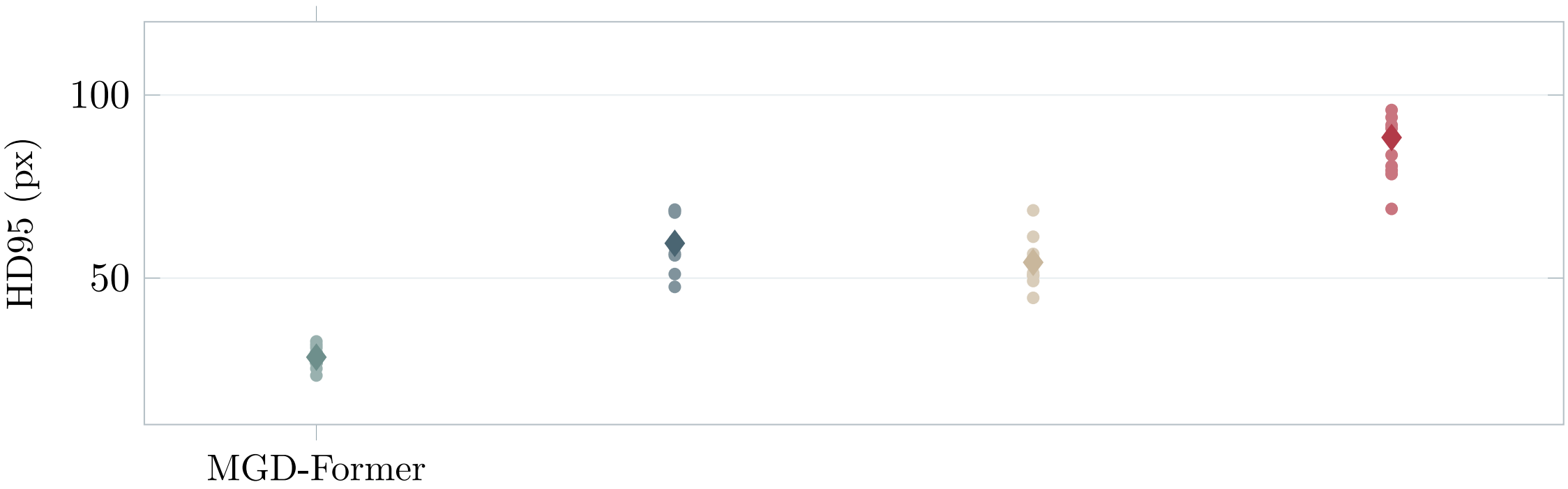

\begin{figure}[htbp]
\centering
\begin{tikzpicture}
\begin{axis}[
  width=0.94\linewidth, height=5.6cm,
  xmin=1, xmax=100, xlabel={epoch}, xlabel style={font=\small},
  ylabel={val Dice}, ylabel style={font=\small}, ymin=0.55, ymax=0.86,
  ymajorgrids, grid style={mist}, axis line style={slate!40}, tick style={slate!60},
  legend style={draw=none, font=\scriptsize, at={(0.5,1.03)}, anchor=south, legend columns=4},
]
\addplot[color=teal!35, line width=0.4pt, sharp plot] coordinates {(2,0.0000) (4,0.2521) (6,0.6815) (8,0.6712) (10,0.6893) (12,0.6905) (14,0.7231) (16,0.7401) (18,0.7369) (20,0.7560) (22,0.7646) (24,0.7707) (26,0.7680) (28,0.7686) (30,0.7825) (32,0.7756) (34,0.7793) (36,0.7696) (38,0.7834) (40,0.7808) (42,0.7905) (44,0.7898) (46,0.7935) (48,0.7882) (50,0.7987) (52,0.7821) (54,0.8001) (56,0.8031) (58,0.7997) (60,0.8031) (62,0.8044) (64,0.7996) (66,0.8044) (68,0.8024) (70,0.8062) (72,0.8028) (74,0.8093) (76,0.8065) (78,0.8081) (80,0.8089) (82,0.8083) (84,0.8075) (86,0.8097) (88,0.8080) (90,0.8085) (92,0.8104) (94,0.8070) (96,0.8105) (98,0.8111) (100,0.8088)};
\addplot[color=teal!35, line width=0.4pt, sharp plot] coordinates {(2,0.7985) (4,0.7968) (6,0.8083) (8,0.8064) (10,0.8033) (12,0.8063) (14,0.8065) (16,0.8099) (18,0.8073) (20,0.8140) (22,0.8126) (24,0.8146) (26,0.8092) (28,0.8100) (30,0.8121) (32,0.8104) (34,0.8141) (36,0.8140) (38,0.8124) (40,0.8117) (42,0.8150) (44,0.8109) (46,0.8121) (48,0.8156) (50,0.8159) (52,0.8170) (54,0.8153) (56,0.8142) (58,0.8158) (60,0.8206) (62,0.8183) (64,0.8165) (66,0.8200) (68,0.8219) (70,0.8248) (72,0.8200) (74,0.8202) (76,0.8210) (78,0.8201) (80,0.8220) (82,0.8234) (84,0.8219) (86,0.8228) (88,0.8232) (90,0.8242) (92,0.8225) (94,0.8215) (96,0.8233) (98,0.8236) (100,0.8224)};
\addplot[color=teal, line width=1.1pt, sharp plot] coordinates {(2,0.0798) (4,0.4464) (6,0.7116) (8,0.7218) (10,0.7214) (12,0.7291) (14,0.7512) (16,0.7648) (18,0.7654) (20,0.7749) (22,0.7803) (24,0.7835) (26,0.7860) (28,0.7870) (30,0.7916) (32,0.7867) (34,0.7896) (36,0.7962) (38,0.7959) (40,0.7949) (42,0.8000) (44,0.8002) (46,0.8020) (48,0.8033) (50,0.8053) (52,0.8048) (54,0.8063) (56,0.8069) (58,0.8065) (60,0.8097) (62,0.8108) (64,0.8073) (66,0.8103) (68,0.8113) (70,0.8117) (72,0.8114) (74,0.8139) (76,0.8136) (78,0.8140) (80,0.8146) (82,0.8143) (84,0.8145) (86,0.8149) (88,0.8144) (90,0.8155) (92,0.8150) (94,0.8138) (96,0.8152) (98,0.8152) (100,0.8149)}; \addlegendentry{MGD-Former}
\addplot[color=slate!35, line width=0.4pt, sharp plot] coordinates {(2,0.2597) (4,0.4609) (6,0.5505) (8,0.5878) (10,0.6111) (12,0.6341) (14,0.6555) (16,0.6688) (18,0.6914) (20,0.7008) (22,0.7130) (24,0.7245) (26,0.7343) (28,0.7403) (30,0.7487) (32,0.7517) (34,0.7562) (36,0.7582) (38,0.7603) (40,0.7643) (42,0.7660) (44,0.7676) (46,0.7667) (48,0.7686) (50,0.7730) (52,0.7775) (54,0.7800) (56,0.7819) (58,0.7836) (60,0.7857) (62,0.7850) (64,0.7858) (66,0.7881) (68,0.7903) (70,0.7909) (72,0.7922) (74,0.7928) (76,0.7942) (78,0.7941) (80,0.7960) (82,0.7966) (84,0.7977) (86,0.7982) (88,0.7989) (90,0.7991) (92,0.7992) (94,0.7992) (96,0.7994) (98,0.7991) (100,0.7996)};
\addplot[color=slate!35, line width=0.4pt, sharp plot] coordinates {(2,0.3447) (4,0.5155) (6,0.5925) (8,0.6321) (10,0.6558) (12,0.6645) (14,0.6799) (16,0.6953) (18,0.7142) (20,0.7273) (22,0.7426) (24,0.7489) (26,0.7580) (28,0.7600) (30,0.7660) (32,0.7718) (34,0.7724) (36,0.7765) (38,0.7808) (40,0.7825) (42,0.7857) (44,0.7880) (46,0.7929) (48,0.7940) (50,0.7969) (52,0.7962) (54,0.7981) (56,0.8008) (58,0.8025) (60,0.8041) (62,0.8054) (64,0.8065) (66,0.8080) (68,0.8080) (70,0.8103) (72,0.8106) (74,0.8113) (76,0.8120) (78,0.8126) (80,0.8135) (82,0.8138) (84,0.8138) (86,0.8155) (88,0.8158) (90,0.8165) (92,0.8166) (94,0.8173) (96,0.8178) (98,0.8181) (100,0.8181)};
\addplot[color=slate, line width=1.1pt, sharp plot] coordinates {(2,0.2975) (4,0.4972) (6,0.5769) (8,0.6101) (10,0.6323) (12,0.6494) (14,0.6690) (16,0.6849) (18,0.7027) (20,0.7137) (22,0.7256) (24,0.7354) (26,0.7425) (28,0.7471) (30,0.7543) (32,0.7583) (34,0.7617) (36,0.7651) (38,0.7692) (40,0.7720) (42,0.7751) (44,0.7763) (46,0.7786) (48,0.7816) (50,0.7837) (52,0.7863) (54,0.7882) (56,0.7901) (58,0.7918) (60,0.7936) (62,0.7944) (64,0.7958) (66,0.7972) (68,0.7981) (70,0.7995) (72,0.8007) (74,0.8018) (76,0.8031) (78,0.8039) (80,0.8049) (82,0.8057) (84,0.8059) (86,0.8066) (88,0.8072) (90,0.8077) (92,0.8079) (94,0.8080) (96,0.8082) (98,0.8083) (100,0.8086)}; \addlegendentry{SegResNet}
\addplot[color=sand!35, line width=0.4pt, sharp plot] coordinates {(2,0.0000) (4,0.0000) (6,0.0007) (8,0.2143) (10,0.5311) (12,0.5664) (14,0.6982) (16,0.6868) (18,0.7377) (20,0.7306) (22,0.7042) (24,0.7006) (26,0.7070) (28,0.7293) (30,0.6940) (32,0.7228) (34,0.7452) (36,0.7601) (38,0.7597) (40,0.7640) (42,0.7840) (44,0.7166) (46,0.7677) (48,0.7040) (50,0.7763) (52,0.7855) (54,0.7770) (56,0.7765) (58,0.7799) (60,0.7818) (62,0.7803) (64,0.7868) (66,0.7747) (68,0.7860) (70,0.7846) (72,0.7920) (74,0.7843) (76,0.7888) (78,0.8006) (80,0.8003) (82,0.7975) (84,0.8066) (86,0.8052) (88,0.8047) (90,0.8034) (92,0.8075) (94,0.8060) (96,0.8078) (98,0.8076) (100,0.8042)};
\addplot[color=sand!35, line width=0.4pt, sharp plot] coordinates {(2,0.0000) (4,0.0000) (6,0.1178) (8,0.6418) (10,0.7194) (12,0.7583) (14,0.7645) (16,0.7765) (18,0.7791) (20,0.7880) (22,0.7873) (24,0.7861) (26,0.7773) (28,0.7941) (30,0.7903) (32,0.7881) (34,0.7892) (36,0.7940) (38,0.8025) (40,0.8006) (42,0.8051) (44,0.8052) (46,0.8083) (48,0.8072) (50,0.8112) (52,0.8117) (54,0.8158) (56,0.8119) (58,0.8121) (60,0.8147) (62,0.8118) (64,0.8058) (66,0.8132) (68,0.8163) (70,0.8155) (72,0.8167) (74,0.8094) (76,0.8109) (78,0.8231) (80,0.8169) (82,0.8224) (84,0.8193) (86,0.8188) (88,0.8173) (90,0.8177) (92,0.8190) (94,0.8211) (96,0.8204) (98,0.8210) (100,0.8214)};
\addplot[color=sand, line width=1.1pt, sharp plot] coordinates {(2,0.0000) (4,0.0000) (6,0.0520) (8,0.4007) (10,0.6382) (12,0.7019) (14,0.7401) (16,0.7493) (18,0.7584) (20,0.7628) (22,0.7470) (24,0.7616) (26,0.7453) (28,0.7732) (30,0.7679) (32,0.7654) (34,0.7773) (36,0.7864) (38,0.7810) (40,0.7882) (42,0.7953) (44,0.7899) (46,0.7866) (48,0.7865) (50,0.7906) (52,0.7968) (54,0.7969) (56,0.7980) (58,0.7957) (60,0.8014) (62,0.7997) (64,0.7985) (66,0.7986) (68,0.8036) (70,0.8008) (72,0.8054) (74,0.7985) (76,0.8034) (78,0.8096) (80,0.8090) (82,0.8104) (84,0.8125) (86,0.8116) (88,0.8118) (90,0.8123) (92,0.8119) (94,0.8126) (96,0.8135) (98,0.8132) (100,0.8133)}; \addlegendentry{AttentionUNet}
\addplot[color=alert!35, line width=0.4pt, sharp plot] coordinates {(2,0.1241) (4,0.1232) (6,0.1567) (8,0.2238) (10,0.2691) (12,0.3086) (14,0.3562) (16,0.4087) (18,0.4578) (20,0.4883) (22,0.5104) (24,0.5256) (26,0.5403) (28,0.5519) (30,0.5588) (32,0.5736) (34,0.5827) (36,0.5914) (38,0.6056) (40,0.6206) (42,0.6329) (44,0.6438) (46,0.6553) (48,0.6653) (50,0.6745) (52,0.6816) (54,0.6897) (56,0.6956) (58,0.7033) (60,0.7078) (62,0.7135) (64,0.7165) (66,0.7203) (68,0.7253) (70,0.7278) (72,0.7303) (74,0.7342) (76,0.7376) (78,0.7397) (80,0.7430) (82,0.7437) (84,0.7446) (86,0.7460) (88,0.7466) (90,0.7462) (92,0.7471) (94,0.7462) (96,0.7469) (98,0.7472) (100,0.7477)};
\addplot[color=alert!35, line width=0.4pt, sharp plot] coordinates {(2,0.5910) (4,0.6002) (6,0.6113) (8,0.6187) (10,0.6230) (12,0.6279) (14,0.6377) (16,0.6449) (18,0.6549) (20,0.6632) (22,0.6708) (24,0.6819) (26,0.6890) (28,0.6996) (30,0.7074) (32,0.7121) (34,0.7189) (36,0.7212) (38,0.7247) (40,0.7309) (42,0.7335) (44,0.7372) (46,0.7405) (48,0.7441) (50,0.7486) (52,0.7501) (54,0.7525) (56,0.7540) (58,0.7554) (60,0.7563) (62,0.7564) (64,0.7583) (66,0.7608) (68,0.7614) (70,0.7612) (72,0.7634) (74,0.7648) (76,0.7667) (78,0.7688) (80,0.7706) (82,0.7711) (84,0.7713) (86,0.7726) (88,0.7738) (90,0.7749) (92,0.7761) (94,0.7759) (96,0.7759) (98,0.7763) (100,0.7762)};
\addplot[color=alert, line width=1.1pt, sharp plot] coordinates {(2,0.2812) (4,0.3097) (6,0.3402) (8,0.3857) (10,0.4131) (12,0.4387) (14,0.4693) (16,0.5017) (18,0.5302) (20,0.5511) (22,0.5659) (24,0.5779) (26,0.5879) (28,0.5966) (30,0.6053) (32,0.6138) (34,0.6232) (36,0.6316) (38,0.6419) (40,0.6537) (42,0.6633) (44,0.6729) (46,0.6828) (48,0.6921) (50,0.6994) (52,0.7059) (54,0.7118) (56,0.7169) (58,0.7220) (60,0.7266) (62,0.7298) (64,0.7343) (66,0.7380) (68,0.7411) (70,0.7438) (72,0.7464) (74,0.7489) (76,0.7508) (78,0.7521) (80,0.7542) (82,0.7543) (84,0.7556) (86,0.7569) (88,0.7578) (90,0.7583) (92,0.7588) (94,0.7588) (96,0.7593) (98,0.7595) (100,0.7598)}; \addlegendentry{UNet}
\end{axis}
\end{tikzpicture}
\caption{Validation Dice learning curves (thin lines are the two seeds, bold line
one of them). All four converge within \nEpochs{} epochs without late decay.
UNet starts lower and climbs more slowly, which explains its lower Dice at the
same budget --- a difference in convergence speed, not in training length.
AttentionUNet shows a marked start-up delay in epochs 2--8 (validation Dice close
to zero for many epochs), consistent with the EMA cold start.}
\label{fig:curves}
\end{figure}
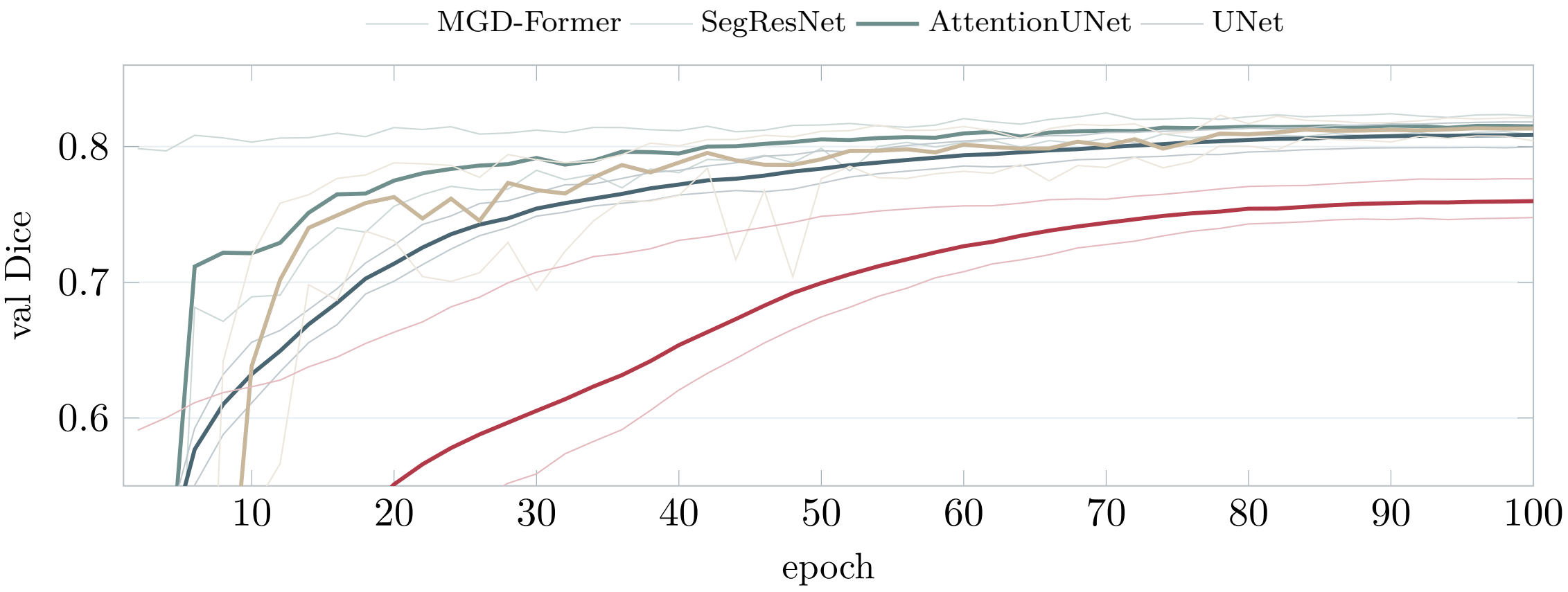

\subsection{Paired tests}\label{sec:paired}

Table~\ref{tab:paired} compares models paired by (fold, seed). Pairing means the
two models in each cell saw exactly the same training and test images; the only
variable is architecture.

\begin{table}[htbp]
\centering
\small
\begin{tabular}{llcccc}
\toprule
Metric & Comparison & Mean diff. & 95\% CI & paired $t$ & Wilcoxon \\
\midrule
\multirow{3}{*}{Dice}
 & vs UNet          & \diffDiceUNet{} & [\diffLoDiceUNet, \diffHiDiceUNet] & $\pTDiceUNet$ & $\pWDiceUNet$ \\
 & vs AttentionUNet & \diffDiceAtt{}  & [\diffLoDiceAtt, \diffHiDiceAtt]   & $\pTDiceAtt$  & $\pWDiceAtt$ \\
 & vs SegResNet     & \diffDiceSeg{}  & [\diffLoDiceSeg, \diffHiDiceSeg]   & $\pTDiceSeg$  & $\pWDiceSeg$ \\
\midrule
\multirow{3}{*}{HD95}
 & vs UNet          & \diffHDUNet{} & [\diffLoHDUNet, \diffHiHDUNet] & $\pTHDUNet$ & $\pWHDUNet$ \\
 & vs AttentionUNet & \diffHDAtt{}  & [\diffLoHDAtt, \diffHiHDAtt]   & $\pTHDAtt$  & $\pWHDAtt$ \\
 & vs SegResNet     & \diffHDSeg{}  & [\diffLoHDSeg, \diffHiHDSeg]   & $\pTHDSeg$  & $\pWHDSeg$ \\
\bottomrule
\end{tabular}
\caption{Paired tests ($n=10$). Negative HD95 differences favour our model. With
$n=10$ the smallest attainable Wilcoxon $p$ is $1.95\times10^{-3}$; that value
indicates all ten pairs point the same direction.}
\label{tab:paired}
\end{table}

Two things must be stated plainly. The Dice difference is statistically
significant ($p<10^{-4}$) but \emph{the effect size is below 1.5 percentage
points}; for a task whose clinical decision threshold is a 5\% dropout area,
this magnitude cannot change any grading decision, so we do not present Dice as
the main contribution. The HD95 difference is both significant and large:
\diffHDSeg{} px relative to SegResNet (CI [\diffLoHDSeg, \diffHiHDSeg]) and
\diffHDUNet{} px relative to UNet, with all ten pairs pointing the same way.

\subsection{Where the boundary error comes from}\label{sec:hd}

Binning test images by the quartile of GT dropout ratio $r$ and taking the median
HD95 per bin:

\begin{table}[htbp]
\centering
\small
\begin{tabular}{lcccc}
\toprule
Method & Q1 (lowest $r$) & Q2 & Q3 & Q4 (highest $r$) \\
\midrule
UNet          & \stratHDUNetQA & \stratHDUNetQB & \stratHDUNetQC & \stratHDUNetQD \\
AttentionUNet & \stratHDAttQA  & \stratHDAttQB  & \stratHDAttQC  & \stratHDAttQD \\
SegResNet     & \stratHDSegQA  & \stratHDSegQB  & \stratHDSegQC  & \stratHDSegQD \\
MGD-Former    & \stratHDMFQA   & \stratHDMFQB   & \stratHDMFQC   & \stratHDMFQD \\
\bottomrule
\end{tabular}
\caption{Median HD95 (px) per quartile of GT dropout ratio.}
\label{tab:strat}
\end{table}

In mild-to-moderate dropout (Q1--Q3) all four architectures sit at 17--24 px with
limited separation; \textbf{the difference comes almost entirely from the heaviest
quartile}: UNet rises to \stratHDUNetQD{} px, SegResNet and AttentionUNet to
\stratHDSegQD{} and \stratHDAttQD{}, whereas our model stays at \stratHDMFQD{} px
--- lower than its own Q1 value.

This distribution has a clear clinical reading: severe dropout is both the
population requiring intensified treatment and the end where grading is most
error-prone. Stability there is worth more than another pixel on easy cases. It
also explains the large effect size in \S\ref{sec:paired} --- not that every case
is better, but that \textbf{the hardest stratum does not collapse}.

\subsection{What area-based metrics cannot see}

\begin{table}[htbp]
\centering
\small
\begin{tabular}{lccc}
\toprule
Method & Instance F1 $\uparrow$ & Count error $\downarrow$ & Dropout-ratio error $\downarrow$ \\
\midrule
UNet          & \instFUNet{} & \cntErrUNet{} & \dropErrUNet{} \\
AttentionUNet & \instFAtt{}  & \cntErrAtt{}  & \dropErrAtt{} \\
SegResNet     & \instFSeg{}  & \cntErrSeg{}  & \dropErrSeg{} \\
MGD-Former    & \instFMF{}   & \cntErrMF{}   & \dropErrMF{} \\
\bottomrule
\end{tabular}
\caption{Instance-level metrics (per-image average). Matching at IoU $>0.5$,
minimum instance area 16 px.}
\label{tab:instance}
\end{table}

\paragraph{This is a negative result and we state it as such.}
Our model is \emph{not} better at instance F1 than SegResNet or AttentionUNet
(\instFMF{} vs \instFSeg{} / \instFAtt), and its count error is worse
(\cntErrMF{} vs \cntErrSeg). In other words: boundaries are more accurate (HD95
two- to three-fold better) but ``counting glands one by one'' did not improve.

The two results are not contradictory. HD95 measures the two-way distance between
overall contours, whereas instance F1 requires \emph{every single} gland to be
separated from its neighbours. In dropout regions glands are dense and touching;
when two neighbours are predicted as one, instance F1 collapses while area and
contour barely move. This is precisely the point: \textbf{neither Dice nor HD95
captures whether the glands are still ``one by one''} --- and that is what
Meiboscore reading actually depends on.

\begin{figure}[htbp]
\centering
\includegraphics[width=\linewidth]{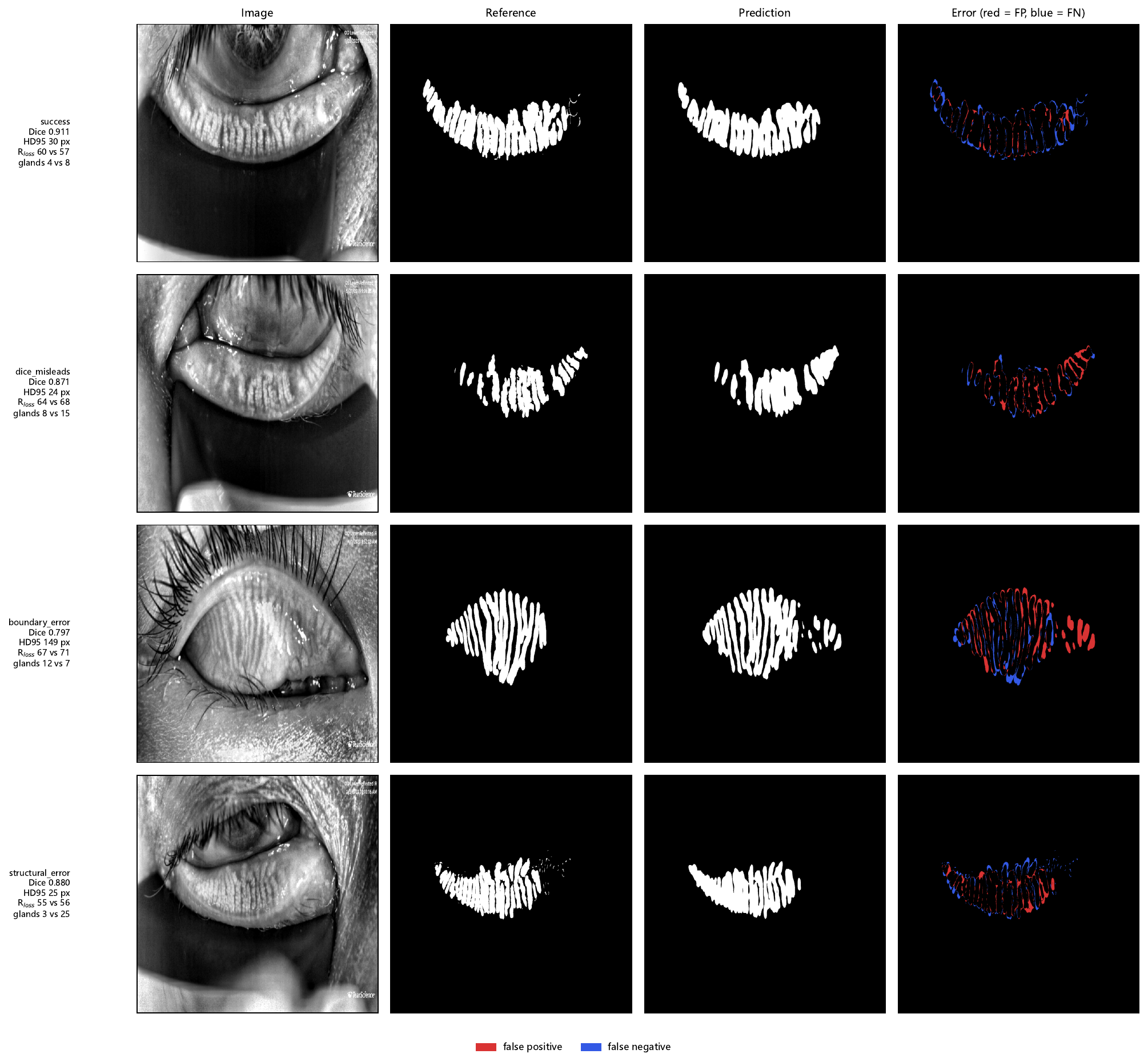}
\caption{Four representative cases (one per row; columns are image, ground truth,
prediction, error map; red = false positive, blue = false negative).
\textbf{Row 1} is a success: Dice 0.911 and the grade is correct.
\textbf{Row 2} shows why Dice misleads: Dice is still 0.871 and HD95 only 24 px,
but the model merges neighbouring glands (15 $\rightarrow$ 8 components) and
predicts a dropout ratio of 64\% against a reference of 68\% --- the boundary looks
excellent while the grade drifts. \textbf{Row 3} is a typical boundary failure:
systematic dilation of the upper and lower rims, Dice 0.797 and HD95 149 px.
\textbf{Row 4} is a structural failure: the model fills an atrophic region with
gland tissue (large red false-positive area), 3 components against 25, while Dice
still reads 0.880 --- an area-based metric does not register this error at all.}
\label{fig:qual}
\end{figure}

\subsection{Clinical endpoint: fixed thresholds, calibration, and a structural problem}\label{sec:clinical}

\paragraph{The current fixed thresholds are nearly useless.}
The engineering default applies the Arita 2008 cut-points $\{5,\,33.3,\,66.7\}$ to
map a continuous dropout ratio to a grade. Applying them directly to the
\emph{predicted} ratio gives QWK against expert grading of only \qwkAritaImg{}
(image-level), at around \accFixedMF{} accuracy --- while predicting the majority
class for every case already reaches \majorityAcc. A grader that cannot beat the
majority class cannot support any claim of clinical value.

\paragraph{A more fundamental problem: the cut-point system does not match this dataset.}
We applied the same cut-points to the \textbf{ground-truth} masks, i.e.\ assuming
perfect segmentation. The ground-truth dropout ratio lies in
$[\aritaRlossMin\%,\;\aritaRlossMax\%]$ and \textbf{never falls below $33.3\%$}.
The first two Arita cut-points ($5\%$ and $33.3\%$) are therefore
\emph{unreachable} on this dataset: applying them to ground-truth masks yields
only grade 2 (\aritaGtGradeTwo{} images) and grade 3 (\aritaGtGradeThree{} images),
with grades 0 and 1 vanishing entirely, and QWK of \aritaGtQwk{}.

This is not a badly tuned threshold but an \textbf{incompatibility between the
cut-point definition and the dropout-ratio definition used by this dataset}. We
therefore treat calibration as a necessary condition rather than an optional
refinement: any work reporting Meiboscore accuracy on this dataset while keeping
the original Arita cut-points will land near QWK 0.1, and that number reflects the
cut-point system, not the model.

\paragraph{Calibration on the validation set helps substantially, but does not
cross the baseline.} Following \S\ref{sec:calib-method} (thresholds fitted on
validation, test used once):

\begin{table}[htbp]
\centering
\footnotesize
\setlength{\tabcolsep}{3.5pt}
\begin{tabular}{lcccc}
\toprule
Method & Fixed QWK & Calib.\ QWK & Calib.\ acc. & $>$ majority \\
\midrule
UNet          & \qwkFixedUNet{} & \qwkCalUNet{} & \accCalUNet{} & no \\
AttentionUNet & \qwkFixedAtt{}  & \qwkCalAtt{}  & \accCalAtt{}  & no \\
SegResNet     & \qwkFixedSeg{}  & \qwkCalSeg{}  & \accCalSeg{}  & no \\
MGD-Former    & \qwkFixedMF{}   & \qwkCalMF{}   & \accCalMF{}   & no \\
\bottomrule
\end{tabular}
\caption{Clinical endpoint (model grade vs expert grade, averaged over 5 folds,
\textbf{image-level}). Thresholds fitted on validation and applied to test; the
image-level majority-class baseline is \majorityAcc. Here ``fixed'' means the
original Arita cut-points, the same source as L0a in Table~\ref{tab:ladder}.}
\label{tab:clinical}
\end{table}

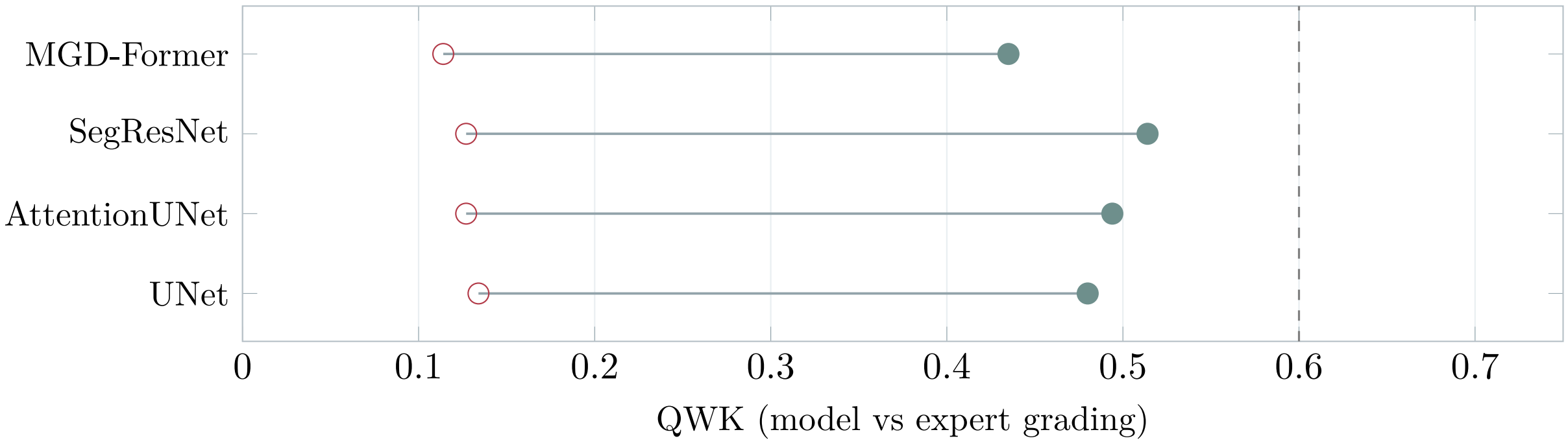
\begin{figure}[htbp]
\centering
\begin{tikzpicture}
\begin{axis}[
  width=0.94\linewidth, height=5.0cm,
  xmin=0, xmax=0.75, xlabel={QWK (model vs expert grading)}, xlabel style={font=\small},
  ytick={1,2,3,4}, yticklabels={UNet,AttentionUNet,SegResNet,MGD-Former},
  yticklabel style={font=\small}, ymin=0.4, ymax=4.6,
  xmajorgrids, grid style={mist}, axis line style={slate!40}, tick style={slate!60},
]
\addplot[only marks, mark=o, mark size=3pt, color=alert, fill=white] coordinates {(0.134,1) (0.127,2) (0.127,3) (0.114,4)};
\addplot[only marks, mark=*, mark size=3pt, color=teal] coordinates {(0.480,1) (0.494,2) (0.514,3) (0.435,4)};
\draw[slate!60, line width=0.7pt] (axis cs:0.134,1) -- (axis cs:0.480,1);
\draw[slate!60, line width=0.7pt] (axis cs:0.127,2) -- (axis cs:0.494,2);
\draw[slate!60, line width=0.7pt] (axis cs:0.127,3) -- (axis cs:0.514,3);
\draw[slate!60, line width=0.7pt] (axis cs:0.114,4) -- (axis cs:0.435,4);
\draw[gray, dashed, line width=0.6pt] (axis cs:0.600,0.4) -- (axis cs:0.600,4.6);
\node[font=\scriptsize, gray, anchor=south] at (axis cs:0.600,4.55) {between readers};
\end{axis}
\end{tikzpicture}
\caption{QWK before and after calibration (hollow = Arita fixed thresholds, filled =
thresholds fitted on validation, grey dashed = inter-reader ceiling \humanQWK).}
\label{fig:calib}
\end{figure}

Three conclusions follow. First, \textbf{calibration is necessary}: QWK rises from
\qwkFixedMF{} to \qwkCalMF{} for our model, showing that the dropout-to-grade
mapping --- not the segmentation --- was the broken step. Second, \textbf{but
calibration is not sufficient}: calibrated accuracy stays below the
majority-class baseline, and the four architectures do not differ significantly
(vs SegResNet $\Delta = \diffClinSeg$, $p = \pClinTSeg$; vs AttentionUNet
$\Delta = \diffClinAtt$, $p = \pClinTAtt$). Third, \textbf{on this single-scalar
channel segmentation accuracy and grading ability are decoupled}: the model with
two- to three-fold better HD95 does not lead on grading. The next subsection shows
that this is not because the signal is lost, but because the channel admits only
one scalar.

\subsection{The theoretical ceiling of the single-scalar channel}\label{sec:ceiling}

After calibration, the natural question is whether ``the thresholds were badly
chosen'' is a sufficient explanation. To answer it we ran an \emph{upper-bound}
experiment: without training anything new, we fitted the three cut-points to
optimality on this very data (an in-sample oracle, i.e.\ giving the approach the
best luck it could have):

\begin{table}[htbp]
\centering
\small
\setlength{\tabcolsep}{4pt}
\begin{tabular}{llcc}
\toprule
Level & Masks & Optimal cut-points & QWK \\
\midrule
Image & \textbf{Ground truth} (perfect) & \oracleThrImgA / \oracleThrImgB / \oracleThrImgC & \qwkOracleImgGT{} \\
Image & Predicted & --- & \qwkOracleImgPred{} \\
Patient (worst quad.) & \textbf{Ground truth} & \oracleThrPatA / \oracleThrPatB / \oracleThrPatC & \qwkOraclePatGT{} \\
Patient (worst quad.) & Predicted & --- & \qwkOraclePatPred{} \\
\bottomrule
\end{tabular}
\caption{Upper bound of the single-scalar channel on the same 999 images;
cut-points are optimised on the same data, so this is an \textbf{optimistic} bound
and not a reportable model performance.}
\label{tab:ceiling}
\end{table}

This table yields the hardest statement in the paper: \textbf{even with perfect
segmentation and optimal cut-points, the QWK ceiling of ``one-dimensional summary
plus three cut-points'' is only \qwkOracleImgGT{} (image-level) /
\qwkOraclePatGT{} (patient-level).} The measured calibrated result of
\qwkCalImg{} already sits against that ceiling, so \textbf{further optimisation of
the cut-points cannot break through structurally}.

Where the bottleneck lies can be located directly with a set of rank
correlations:

\begin{itemize}[leftmargin=1.6em]
\item predicted vs ground-truth dropout ratio: Spearman \spearmanPredGt, mean
absolute error only \rlossMaePredGt{} percentage points --- \textbf{the
segmentation-derived dropout ratio is quite accurate};
\item ground-truth dropout ratio vs expert grade: Spearman only \spearmanGtExpert;
\item predicted dropout ratio vs expert grade: Spearman \spearmanPredExpert.
\end{itemize}

In other words, however accurately the dropout ratio is estimated, its rank
correlation with the expert grade is only about 0.5; \textbf{the information is
not lost at the pixel level but at the step that compresses morphology into one
scalar}.

\subsection{The bottleneck is summarisation and decision, not segmentation}\label{sec:bottleneck}

The preceding two subsections show that neither the fixed cut-points nor
calibration alone works, but they do not say whether the clinical signal is still
present in the masks. To localise the bottleneck we built a six-level ladder in
which every level reuses the same patient folds and the same prediction masks,
and uses only features available at inference time (predicted dropout ratio,
gland count, area fraction, area variability, largest-component share, mean
elongation, mean solidity, border-contact fraction, perimeter-to-area ratio). No
feature requires a ground-truth mask.

\begin{table}[htbp]
\centering
\small
\begin{tabular}{llccc}
\toprule
Level & Construction & QWK & Accuracy & macro-F1 \\
\midrule
L0a & Arita fixed cut-points (default) & \qwkLadZeroArita{} & --- & --- \\
L0b & Validation-fitted cut-points (calibration only) & \qwkLadZero{} & \accLadZero{} & \fOneLadZero{} \\
L1  & Single-scalar ordinal regression & \qwkLadOne{}   & \accLadOne{}   & \fOneLadOne{} \\
L2  & Ordinal head with morphology     & \qwkLadTwo{}   & \accLadTwo{}   & \fOneLadTwo{} \\
L3  & L2 $+$ rater-aware soft labels   & \qwkLadThree{} & \accLadThree{} & \fOneLadThree{} \\
L4  & L2 $+$ reader ensemble           & \qwkLadFour{}  & \accLadFour{}  & \fOneLadFour{} \\
\bottomrule
\end{tabular}
\caption{Grading ladder (\textbf{patient level, worst-quadrant convention},
$n=332$ patients). All levels consume the same prediction masks; only
summarisation and decision rules differ. L0a uses the Arita cut-points
(MGD-Former, 5 folds); L0b--L4 come from \texttt{rater\_o4}. The majority-class
baseline under this convention is $0.556$, a different reference frame from the
image-level \majorityAcc{} in Table~\ref{tab:clinical}.}
\label{tab:ladder}
\end{table}

\paragraph{This ladder corrects an error of attribution in our earlier draft.}
The draft labelled L0 as ``fixed cut-points (current pipeline)'' with a value of
0.509, but that number actually came from \textbf{validation-fitted (calibrated)}
cut-points; the genuine Arita cut-points give only \qwkLadZeroArita. The correct
reading is \textbf{two-stage}:

\begin{itemize}[leftmargin=1.6em]
\item \textbf{calibration} (L0a $\rightarrow$ L0b, $\dLadCal$): replacing the
cut-points alone recovers about 0.39;
\item \textbf{summarisation and decision} (L0b $\rightarrow$ L2, $\dLadTotal$):
a further 0.22.
\end{itemize}

Both are necessary: calibration alone is capped by the ceiling of
\S\ref{sec:ceiling} (\qwkOraclePatGT), while summarisation alone would start from
\qwkLadZeroArita.

Three steps contribute (paired bootstrap over patients):

\begin{itemize}[leftmargin=1.6em]
\item L0b$\rightarrow$L1 ($\dLadDec$): the fixed cut-point is replaced by a learned
ordinal link, and per-sample argmax by expected grade plus marginal matching.
This single step recovers most of the gap.
\item L1$\rightarrow$L2 ($\dLadFeat$): gland morphology features are added.
\item L2$\rightarrow$L3 ($\dLadSoft$, 95\% CI [\ciLadSoftLo, \ciLadSoftHi]):
hard labels are replaced by the latent-truth posterior of an ordinal
Dawid--Skene model. \textbf{No detectable gain.}
\end{itemize}

The $\dLadTotal$ from L0b to L2 comes entirely from summarisation and decision,
\textbf{none of it from better segmentation} --- all levels consume the same
masks. Hence ``segmentation gains do not transfer to grading'' is better
explained by ``a one-dimensional summary plus a fixed cut-point keeps morphology
out of the decision'' than by ``segmentation is useless''.

Two caveats on comparability. First, this table is patient-level
worst-quadrant while Table~\ref{tab:clinical} is image-level; the two are not
directly comparable, and the quadrant-mean convention shows the same ordering
(L0 \qwkLadMeanZero{} $\rightarrow$ L2 \qwkLadMeanTwo). Second, \qwkLadTwo{}
exceeds inter-reader agreement (patient-level \humanCeilMax), but the reference
here is the six-rating consensus (reliability \raterICC), far more stable than
any individual reader; this must not be read as ``super-human''.

\textbf{This ladder is exploratory and not a pre-registered primary result.} The
head is trained on features produced by the segmentation models of the other
folds, and those models saw the evaluation fold's patients during their own
training --- a second-order information leak. Differences between levels remain
comparable (same features, same splits), but absolute values should be read as an
upper bound and require confirmation with strictly nested retraining. Two sanity
checks support the direction: none of the \nPatients{} patients crosses folds,
and permuting the labels collapses the same pipeline to QWK near zero ($0.08$).

\subsection{Which segmentation errors change the grading decision}\label{sec:errorflip}

The previous two subsections show that the one-dimensional channel is narrow, but
they do not answer the practical question: \textbf{if segmentation is to be
improved at all, which class of error should be attacked first?} This subsection
answers it with mask surgery only --- no training, no new variables.

We apply 17 controlled perturbations to the \flipNImg{} \textbf{ground-truth}
gland masks (\flipNRows{} trials in total), map the $R_{\text{loss}}$ before and
after each perturbation through the same calibrated cut-points, and record the
probability of a \emph{grade flip}. Starting from ground truth is the point: it
measures \emph{how lethal an error type is}, not where our particular model
happens to fail.

\begin{table}[htbp]
\centering
\small
\begin{tabular}{lccc}
\toprule
Error type & mean $\Delta R_{\text{loss}}$ (pp) & Flip rate & Flip rate (Arita) \\
\midrule
\multicolumn{4}{l}{\textit{Boundary errors (what HD95 measures)}} \\
Erode 1 px            & \drErodeOne  & \flipErodeOne\%  & --- \\
Erode 2 px            & \drErodeTwo  & \flipErodeTwo\%  & --- \\
Erode 5 px            & ---          & \flipErodeFive\% & --- \\
Erode 10 px           & ---          & \flipErodeTen\%  & --- \\
Dilate 2 px           & ---          & \flipDilateTwo\% & --- \\
\midrule
\multicolumn{4}{l}{\textit{Local boundary errors (random 25\% of glands --- closer to real model error)}} \\
Local erode 2 px      & ---          & \flipLocalErodeTwo\%  & --- \\
Local erode 10 px     & ---          & \flipLocalErodeTen\%  & --- \\
\midrule
\multicolumn{4}{l}{\textit{Topological / structural errors}} \\
Break one gland       & \drBreak     & \flipBreak\%      & --- \\
Drop 1 gland          & \drDropOne   & \flipDropOne\%    & --- \\
Drop 3 glands         & ---          & \flipDropThree\%  & --- \\
Drop ROI left quarter & ---          & \flipDropRoiQuarter\% & --- \\
\bottomrule
\end{tabular}
\caption{Grade-flip rate under controlled perturbations ($n=\flipNImg$ images,
\flipNRows{} trials). Cut-points are fitted to optimality on the ground-truth
masks, so the table measures the lethality of an error type rather than the
behaviour of one particular threshold setting.}
\label{tab:errorflip}
\end{table}

\paragraph{The first finding undermines our own selling point.}
\textbf{Boundary errors almost never flip the grade, whereas losing a single gland
flips it immediately}: a uniform 2 px erosion flips \flipErodeTwo\%, but dropping
one gland flips \flipDropOne\% and dropping three flips \flipDropThree\%.
More strikingly, \textbf{breaking} a gland --- a 3 px cut across its middle ---
changes the dropout ratio by only \drBreak{} percentage points and flips the grade
in \flipBreak\% of cases. One gland split into two leaves the area, the dropout
ratio and the grade essentially untouched, yet clinically it is an unambiguous sign
of gland discontinuity.

\paragraph{The second finding corrects an over-optimistic reading of boundary sensitivity.}
Uniform 1 px erosion already flips \flipErodeOne\%, which looks alarming. But real
model error is \emph{local}: a few glands are off, not all of them shrunk
identically. Restricting the perturbation to a random 25\% of glands drops the flip
rate at 2 px to \flipLocalErodeTwo\%, and at 10 px to only \flipLocalErodeTen\%.
Converting the actual $R_{\text{loss}}$ discrepancy between prediction and ground
truth into an equivalent uniform boundary displacement (via a distance-transform
calibration) gives a median of \equivPxMean{} px (90th percentile
\equivPxPninety{} px); \textbf{between architectures the difference corresponds to
just \archSpreadEquivPx{} px}.

\paragraph{The third finding is the least comfortable one.}
If the inter-architecture difference is worth only \archSpreadEquivPx{} px of
boundary displacement, and a uniform 2 px erosion has only just started to flip
grades while a local 2 px error flips \flipLocalErodeTwo\%, then \textbf{the
reduction of HD95 from 88 px to 28 px produces almost no observable benefit at the
decision level of this task}. This does not make HD95 meaningless; it means that
\textbf{selecting models by HD95 and training with a Dice loss are nearly
orthogonal to the question of whether the grade is right}.

\subsection{Which segmentation metric actually predicts grading accuracy}\label{sec:metriccorr}

The previous subsection can be tested directly with a cross-run correlation. For
each of the \corrNRuns{} independent runs we compute a ``decision QWK'' (predicted
and ground-truth $R_{\text{loss}}$ each mapped through that fold's calibrated
cut-points) and correlate it with the run's segmentation metrics by Spearman rank
correlation:

\begin{table}[htbp]
\centering
\small
\begin{tabular}{lcc}
\toprule
Segmentation metric & Spearman $\rho$ vs decision QWK & Rank \\
\midrule
Dropout-ratio error ($|\Delta R_{\text{loss}}|$) & \corrDropoutErr & 1 \\
ASSD                                             & \corrAssd       & 2 \\
clDice                                           & \corrCldice     & 3 \\
HD95                                             & \corrHd         & 4 \\
Instance F1                                      & \corrInstF      & 5 \\
Dice                                             & \corrDice       & 6 \\
Count error                                      & \corrCntErr     & 7 \\
\bottomrule
\end{tabular}
\caption{Predictive power of segmentation metrics for ``decision QWK'' across
$n=\corrNRuns$ runs (Spearman rank correlation; a negative sign means smaller is
better).}
\label{tab:metriccorr}
\end{table}

\textbf{Dice comes last} (\corrDice): the metric that dominates model selection in
this field is the weakest predictor of whether the grade is right. Direct error
metrics (dropout-ratio error, ASSD) and topological metrics (clDice) rank first.

Three independent lines of evidence converge on this. First, the mask surgery of
Table~\ref{tab:errorflip} yields the same ordering. Second, the oracle bound of
\S\ref{sec:ceiling} shows the single-scalar channel is capped. Third, the ladder of
\S\ref{sec:bottleneck} shows that changing the summarisation helps more than
changing the segmentation.

The practical recommendation is therefore: \textbf{on this task, model selection
should look at dropout-ratio error or clDice rather than Dice, and the loss should
optimise topological and instance-level objectives directly}
(\S\ref{sec:discussion}).

\subsection{How much of the flip rate is recoverable by more accuracy}\label{sec:power}

The previous subsection shows boundary errors are not lethal, but it leaves the
actionable question open: \textbf{if the $R_{\text{loss}}$ error were halved, how
far would the flip rate fall?} We answer it with a power analysis over
\decNSamples{} (image $\times$ run) samples, rescaling each image's
$R_{\text{loss}}$ error by a factor $k$ and recomputing the grade with that fold's
original cut-points:

\begin{table}[htbp]
\centering
\small
\begin{tabular}{lccccc}
\toprule
Error scale $k$ & 1.00 & 0.75 & 0.50 & 0.25 & 0.00 \\
\midrule
Flip rate & \decFlipRate\% & \decPowerThreeQuarter\% & \decPowerHalf\% & \decPowerQuarter\% & 0\% \\
\bottomrule
\end{tabular}
\caption{Flip rate as a function of error scale ($n=\decNSamples$). $k=1$ is the
measured level; $k=0$ is the perfect-segmentation bound.}
\label{tab:power}
\end{table}

\paragraph{This curve explains everything else.}
The measured flip rate is \decFlipRate\% with a median absolute $R_{\text{loss}}$
error of \decMedianAbsErr{} percentage points. Halving the error drops the flip
rate to \decPowerHalf\%; quartering it drops it to \decPowerQuarter\%.
\textbf{The relation is close to linear}, which matters: it says that the grading
failure really is caused by the dropout ratio being insufficiently accurate, and
not by some hidden extra factor.

The same table carries the bad news. \textbf{Obtaining a materially lower flip
rate requires an order-of-magnitude improvement, not a few points.} Going from
\decFlipRate\% to 10\% needs the error cut to a quarter of today's level, whereas
the spread of $R_{\text{loss}}$ error across the four architectures is only 2.35
percentage points (an equivalent boundary displacement of \archSpreadEquivPx{} px)
--- \textbf{nowhere near that magnitude}. Changing architecture therefore cannot
fix grading, which closes the loop with the ladder of \S\ref{sec:bottleneck}.

\paragraph{An honest negative result.}
The obvious idea is to use the distance from the prediction to the nearest
cut-point as a review trigger: close to a cut-point, send it to a clinician. We
swept review bands from 0.5 to 5 percentage points, and the signal is
\textbf{almost useless} --- the deferral rate rises from 8\% to 74\% while the flip
rate on the retained set stays at about 39\%, occasionally even worsening. The
reason is that flipped cases have a median error of \decFlipMedianAbsErr{}
percentage points while their median distance to a cut-point is only
\decFlipMedianGap{} points; for \decShareGapLeMedianErr\% of flipped cases that
distance is \textbf{smaller than the typical model error}. These cases are not
``one small improvement away from being right''; they are cases where the
ground-truth value itself sits against the cut-point.

This yields the most practical conclusion of the paper: \textbf{a review trigger
cannot come from the distance to a cut-point; it must come from a source
independent of $R_{\text{loss}}$} (segmentation uncertainty, morphometric
evidence, or consistency across repeated inferences). That turns conformal /
deferral work from an optional bonus into a necessity --- but with a different
signal, not the cut-point distance.

\begin{figure}[htbp]
\centering
\includegraphics[width=\linewidth]{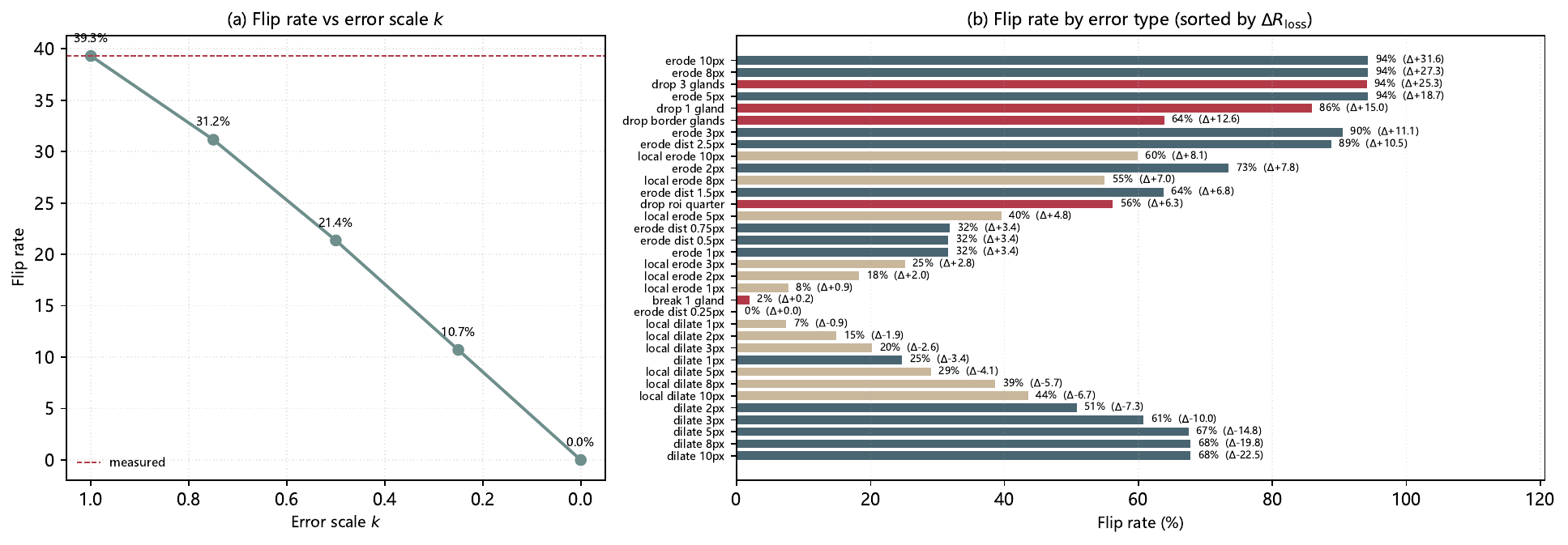}
\caption{(a) Rescaling the $R_{\text{loss}}$ error by a factor $k$ and recomputing the
grade gives the full accuracy-to-flip-rate curve ($k=1$ measured, $k=0$ perfect
segmentation). (b) Flip rate of the 17 controlled perturbations, sorted by mean
$\Delta R_{\text{loss}}$; red denotes topological/structural errors, sand local
boundary errors, slate global boundary errors. \textbf{The two classes differ by
roughly a factor of 45 in clinical consequence}: breaking one gland flips
\flipBreak\% of cases, dropping one gland flips \flipDropOne\%; yet real model error
(an equivalent boundary displacement of \archSpreadEquivPx{} px) occupies only the
leftmost sliver of the curve.}
\label{fig:flip}
\end{figure}

\subsection{Effect of the decision-aware loss}\label{sec:dalresults}

\S\ref{sec:dal} defines two ways of writing ``grade flip'' into the training
objective. This subsection tests them against the criteria registered in
\S\ref{sec:preregister}, which \textbf{were fixed before any training started and are
not revised with the results}.

\paragraph{Experimental groups.}
All three groups share the identical protocol with the baseline (patient-level 5
folds $\times$ 2 seeds, \nEpochs{} epochs, learning rate \baseLR, EMA $0.99$,
8$\times$ TTA evaluation); the only difference is the loss:

\begin{itemize}[leftmargin=1.6em]
\item \textbf{B0} (baseline): the existing composite loss, reusing the ten
MGD-Former runs of \S\ref{sec:setup};
\item \textbf{B1} (sample weighting): $\sigma=2.0$ pp, decision-sensitive weighted
sampling;
\item \textbf{B2} (margin hinge): $\lambda=0.2$, margin band $b=1.0$ pp;
\item \textbf{B3} (combined): $\sigma=2.0$ pp and $\lambda=0.2$.
\end{itemize}

\paragraph{Pre-registered criteria.}
All three must hold for the method to count as established:

\begin{enumerate}[leftmargin=1.6em]
\item[\textbf{C1}] decision QWK improves by $\Delta \ge 0.030$ with a patient-level
paired bootstrap (4000 resamples) 95\% CI excluding zero;
\item[\textbf{C2}] Dice drops by no more than 0.005 relative to the baseline;
\item[\textbf{C3}] flip rate drops by at least 5 percentage points.
\end{enumerate}

The 0.030 threshold comes from statistical power: with $n=332$ patients the standard
error of a single QWK is about $0.030$, and after pairing
$\mathrm{SE}(\Delta)\approx0.013$--$0.023$, so the detectable increment is
$0.030$--$0.045$. Anything below that is statistically indistinguishable from zero
and cannot support a claim that the method works.

\begin{table}[htbp]
\centering
\small
\setlength{\tabcolsep}{4pt}
\begin{tabular}{lccccc}
\toprule
Group & Dice & Flip (\%) & QWK & $\Delta$QWK [95\% CI] & C1/C2/C3 \\
\midrule
B0 baseline      & \dalBaseDice & \dalBaseFlip & \dalBaseQwk & --- & --- \\
B1 sample weight & \dalBoneDice & \dalBoneFlip & \dalBoneQwk
                 & \dalBoneDelta{} [\dalBoneCiLo, \dalBoneCiHi] & \dalBoneCone/\dalBoneCtwo/\dalBoneCthree \\
B2 margin hinge  & \dalBtwoDice & \dalBtwoFlip & \dalBtwoQwk
                 & \dalBtwoDelta{} [\dalBtwoCiLo, \dalBtwoCiHi] & \dalBtwoCone/\dalBtwoCtwo/\dalBtwoCthree \\
B3 combined      & \dalBthreeDice & \dalBthreeFlip & \dalBthreeQwk
                 & \dalBthreeDelta{} [\dalBthreeCiLo, \dalBthreeCiHi] & \dalBthreeCone/\dalBthreeCtwo/\dalBthreeCthree \\
\bottomrule
\end{tabular}
\caption{Three-group comparison of the decision-aware loss (patient level, 5 folds
$\times$ 2 seeds). The criteria column lists C1 ($\Delta$QWK $\ge 0.030$ with CI
excluding zero), C2 (Dice non-inferiority) and C3 (flip rate down $\ge 5$ pp).
$\Delta$QWK is the paired difference against B0, with the CI from a patient-level
cluster bootstrap (4000 resamples) that \textbf{recomputes QWK after every
resample} (QWK is a set-level statistic and cannot be decomposed per image and
averaged).}
\label{tab:dal}
\end{table}

\paragraph{Verdict: H0 is not rejected.}
None of the three groups passes C1, and no group satisfies all three criteria.
Under the pre-registered rule we therefore cannot claim that the decision-aware loss
improves grading.

The \emph{shape} of this failure is informative, however, and each group deserves
reading separately:

\begin{itemize}[leftmargin=1.6em]
\item \textbf{B2 (margin hinge) is the only group whose effects all point the right
way}: decision QWK \dalBtwoDelta, flip rate \dalBtwoFlipDelta{} pp, Dice
\dalBtwoDiceDelta{} (C2 passes). All
three directions agree with the hypothesis, but the magnitudes are roughly a third
of what the criteria demand and the 95\% CI crosses zero.
\item \textbf{B1 (sample weighting) and B3 (combined) go the other way}: decision QWK
\dalBoneDelta{} and \dalBthreeDelta, flip rate up by \dalBoneFlipDelta{} and
\dalBthreeFlipDelta{} percentage points, and Dice down
by \dalBoneDiceDelta{} and \dalBthreeDiceDelta.
\item Across all three groups the \textbf{dropout-ratio MAE barely moves}
(\dalBaseMae{} $\rightarrow$ \dalBoneMae{} / \dalBtwoMae{} / \dalBthreeMae{} pp).
\end{itemize}

\paragraph{This result is fully consistent with --- and corroborates --- the power
analysis of \S\ref{sec:power}.} That curve predicted that flip rate is nearly linear
in $R_{\text{loss}}$ error and that driving the flip rate from \decFlipRate\% to 10\%
requires cutting the error to a quarter. The MAE of all three DAL groups stays
between 4.6 and 4.8 pp: \textbf{the loss function did not actually change the
accuracy of the dropout-ratio estimate}. Since a flip is by definition the event
``the error crossed a cut-point'', with an unchanged error distribution reweighting
samples or reshaping the hinge can only rearrange \emph{which} images flip, not
reduce \emph{how many} do.

The \dalBtwoDelta{} of B2 is precisely this picture in quantitative form: the hinge does
move a few boundary cases onto the safer side, but the total is capped by the error
distribution itself, which is why the effect is about a third of the detectable
threshold. \textbf{We report it as ``direction consistent but below the detectable
threshold'' and make no claim of efficacy.}

\paragraph{This in turn strengthens the paper's central claim.}
If even writing the flip directly into the loss cannot significantly improve the
decision, the location of the bottleneck becomes clearer:
\textbf{it is not a training trick, it is the step that compresses multiple
morphological features into a single scalar.} This agrees with the oracle bound of
\S\ref{sec:ceiling} (perfect masks plus optimal cut-points still cap QWK at
\qwkOraclePatGT) and with the metric audit of \S\ref{sec:metriccorr} (Dice ranks last,
$\rho=\corrDice$). Three independent lines of evidence --- an upper bound, a metric
audit, and a training intervention --- \textbf{converge on one conclusion}, which is
harder to rebut than any single positive result.

\paragraph{One quantity that must be reported either way.}
The baseline flip rate is \dalBaseFlip\%. On this dataset, even the best single-scalar
scheme leaves roughly one test image in three already on the wrong side at the level
of ``predicted $R_{\text{loss}}$ versus reference $R_{\text{loss}}$''. That is the
quantitative basis for the claim in \S\ref{sec:trigger} that a review trigger must
change its signal source, and it explains why neither ``a bit more segmentation'' nor
``another loss function'' can push that number down by an order of magnitude.

\subsection{Zero-shot cross-device transfer}\label{sec:external}

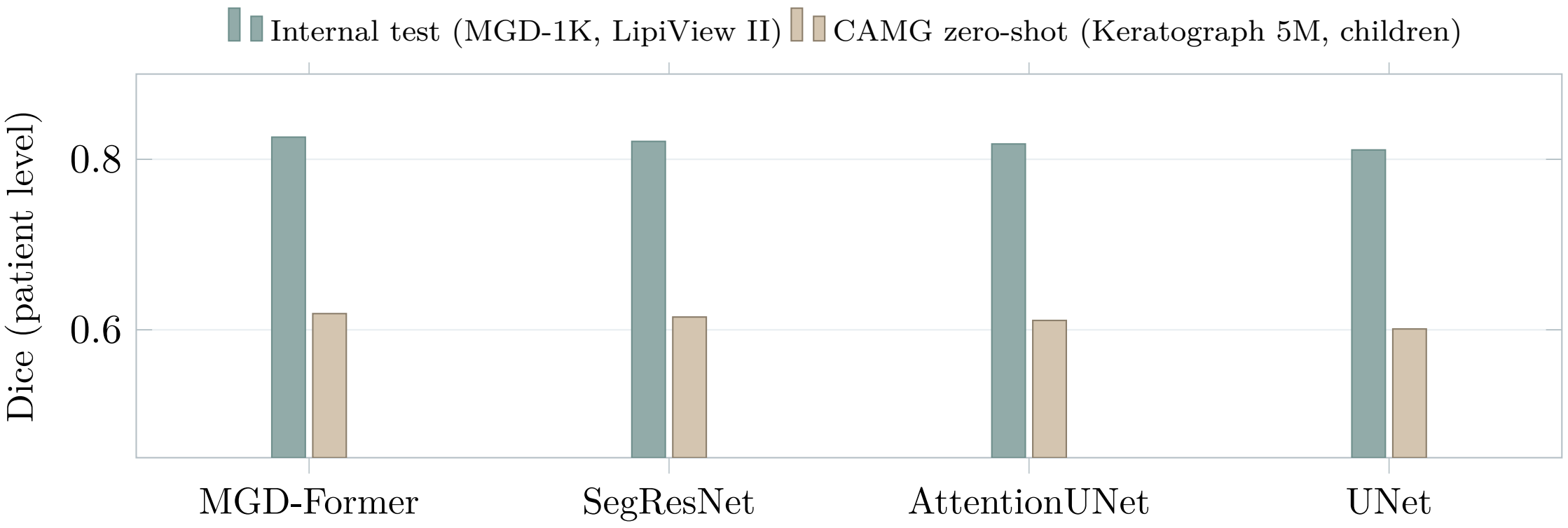
\begin{figure}[htbp]
\centering
\begin{tikzpicture}
\begin{axis}[
  width=0.94\linewidth, height=5.2cm,
  ybar, bar width=9pt,
  ymin=0.45, ymax=0.90, ylabel={Dice (patient level)}, ylabel style={font=\small},
  symbolic x coords={MF,Seg,Att,UNet}, xtick=data,
  xticklabels={MGD-Former,SegResNet,AttentionUNet,UNet},
  xticklabel style={font=\small},
  ymajorgrids, grid style={mist}, axis line style={slate!40}, tick style={slate!60},
  enlarge x limits=0.16,
  legend style={draw=none, font=\scriptsize, at={(0.5,1.03)}, anchor=south, legend columns=2},
]
\addplot[fill=teal!75, draw=teal] coordinates {(MF,0.826) (Seg,0.821) (Att,0.818) (UNet,0.811)}; \addlegendentry{Internal test (MGD-1K, LipiView II)}
\addplot[fill=sand!80, draw=sand!70!black] coordinates {(MF,0.619) (Seg,0.615) (Att,0.611) (UNet,0.601)}; \addlegendentry{CAMG zero-shot (Keratograph 5M, children)}
\end{axis}
\end{tikzpicture}
\caption{Internal versus zero-shot external Dice. The drop is nearly identical
across architectures (about 0.21), indicating that performance loss is driven by
the domain shift itself rather than by any architecture's robustness.}
\label{fig:external}
\end{figure}

Table~\ref{tab:external} and Fig.~\ref{fig:external} report CAMG results with no
fine-tuning, no threshold adjustment and no histogram matching.

\begin{table}[htbp]
\centering
\small
\begin{tabular}{lcccc}
\toprule
Method & Internal Dice & CAMG Dice & $\Delta$ & CAMG HD95 (px) \\
\midrule
UNet          & \diceUNet{} & \diceExtUNet{} & \diffExtUNet{} & \hdExtUNet{} \\
AttentionUNet & \diceAtt{}  & \diceExtAtt{}  & \diffExtAtt{}  & \hdExtAtt{} \\
SegResNet     & \diceSeg{}  & \diceExtSeg{}  & \diffExtSeg{}  & \hdExtSeg{} \\
MGD-Former    & \diceMF{}   & \diceExtMF{}   & \diffExtMF{}   & \hdExtMF{} \\
\bottomrule
\end{tabular}
\caption{Zero-shot cross-device transfer (CAMG, 96 images, fold-0 weights;
$\Delta$ = CAMG minus internal). Three simultaneous shifts: LipiView II
$\rightarrow$ Keratograph 5M, adult $\rightarrow$ paediatric, both eyelids
$\rightarrow$ upper only.}
\label{tab:external}
\end{table}

The key observation has to be split into two statements, because the evidence
supports only one and a half of them:

\begin{itemize}[leftmargin=1.6em]
\item \textbf{The drop is architecture-independent}: the four $\Delta$ values
range from \diffExtSeg{} to \diffExtUNet, a spread below 0.005. This is robust;
\item \textbf{the Dice ranking is preserved} --- MGD-Former still has the highest
external Dice. But \textbf{the HD95 ranking loses its discrimination externally}:
MGD-Former (\hdExtMF) and UNet (\hdExtUNet) differ by less than one pixel,
whereas internally they differ by 60 pixels. We therefore do not claim that the
HD95 advantage transfers.
\end{itemize}

Together these suggest that domain shift acts as a systematic, largely
architecture-orthogonal effect. It cannot be fixed by a stronger backbone; it
needs targeted domain adaptation or standardised acquisition.

\paragraph{Why this number does not demonstrate clinical usability.}
CAMG masks were produced by an AI model and subsequently corrected by experts;
evaluating another AI model against them is circular. The public subset is only
96 images, paediatric and upper-eyelid only, far from the adult bilateral
clinical scenario. Moreover all length metrics (HD95, ASSD) are in \textbf{pixels}
and are not directly comparable across devices with different resolutions
(\S\ref{sec:limits}). We therefore report this as a \emph{lower bound on
generalisation}, not as evidence of deployability.

\section{Discussion}\label{sec:discussion}

\subsection{What each metric actually measures}

Taken together, the results force an uncomfortable but useful conclusion:

\begin{center}
\small
\begin{tabular}{p{2.0cm}p{3.0cm}p{4.0cm}p{4.4cm}}
\toprule
Metric & Measures & Result here & Clinical relevance \\
\midrule
Dice & area overlap & spread $<0.015$, saturated & low --- reading depends on shape and continuity \\
HD95 & two-way contour distance & 2--3$\times$ better, reproducible & medium --- captures boundary fit \\
Instance F1 & whether glands are separated & \textbf{no advantage} (\instFMF{} vs \instFSeg) & \textbf{high} --- core of Meiboscore reading \\
\bottomrule
\end{tabular}
\end{center}

This table explains why ``chasing Dice'' has not moved clinical practice: what
determines the grade is whether glands are \emph{still one by one}, and neither
Dice nor HD95 is sensitive to that topological change. A gland predicted as two
pieces with a narrow gap keeps its area (high Dice) and its contour (low HD95),
yet clinically this is a transition from grade 1 to grade 2.

Our HD95 advantage is therefore \emph{real and meaningful} --- the model does
learn finer boundaries --- but it is not the endpoint. Supporting grading
requires topological objectives and metrics (centre-line continuity,
instance-level counting losses) rather than further optimisation of pixel
overlap.
A cheaper route that needs no retraining is to aggregate morphology
explicitly before the ordinal decision (\S\ref{sec:bottleneck}); the two are
complementary --- the former addresses the cause, the latter is usable today.

\subsection{Why grading lags: a three-layer attribution}\label{sec:attrib}

A model with two- to three-fold better HD95 does not lead on clinical grading
(\S\ref{sec:clinical}). The ladder in \S\ref{sec:bottleneck} decomposes that
negative result into three layers, each of which can be falsified on its own.

\begin{enumerate}[leftmargin=1.6em]
\item \textbf{Summarisation: morphology is compressed into one scalar.} Going from
a continuous dropout ratio to a grade involves only three cut points. Once they
are fixed, any model improvement can propagate only through ``is the dropout ratio
more accurate'' --- and dropout ratio is an area-based quantity, exactly where all
four architectures perform similarly (\dropErrMF{} vs \dropErrSeg). L0$\rightarrow$L2
tests this directly: on identical masks, changing only summarisation and decision
raises patient-level QWK from \qwkLadZero{} to \qwkLadTwo.
\item \textbf{Labels: not the main bottleneck.} The six-rating mean has a
reliability (ICC) of \raterICC{} (single rating \raterICCSingle), so at most about
8\% of the variance is recoverable by denoising. Modelling reader noise explicitly
(L3) adds \dLadSoft{} (95\% CI [\ciLadSoftLo, \ciLadSoftHi]), consistent with that
bound. This negative result is useful too: it rules out ``re-annotate the data and
grading will be fixed'' as a research direction.
\item \textbf{Decision: class imbalance drags ordinal probabilities toward the
majority class.} Grade 1 accounts for 61.2\% of GT. Per-sample argmax shrinks
predictions toward the majority class --- accuracy looks acceptable while QWK
collapses. Switching to expected grade plus marginal matching improves the same
head substantially, requires no additional annotation, and is therefore the
cheapest deployment-level fix.
\end{enumerate}

One apparent contradiction needs resolving: inter-reader QWK is only \humanQWK,
whereas the six-rating mean has an ICC of \raterICC. The two are compatible ---
QWK squares the grade difference, so a single cross-grade disagreement is heavily
penalised, while ICC is a variance decomposition measuring how stable the mean is.
The same data are therefore simultaneously ``two readers agree only moderately''
and ``the six-rating mean is quite stable''. This is precisely why using the
consensus as a training target is methodologically sound yet still clinically
cautious.

\paragraph{Two ceilings, two reference frames --- never interchangeable.}
Two numbers in this paper are frequently quoted side by side although they are
measured on \emph{different} frames:

\begin{itemize}[leftmargin=1.6em]
\item \humanQWK: image-level inter-observer QWK after majority-voting each
reader's three rounds ($n=997$ images);
\item \humanCeilMax: agreement under the \textbf{patient-level worst-quadrant}
convention ($n=332$ patients).
\end{itemize}

The patient-level frame is systematically higher because it aggregates away
image-level fluctuation. We therefore use each number only where the frame matches:
Table~\ref{tab:clinical} is image-level and quotes \humanQWK; Table~\ref{tab:ladder}
is patient-level and quotes \humanCeilMax. Swapping them produces two opposite
illusions --- ``the model beats humans'' or ``the model is far below humans'' ---
which is exactly where same-field comparisons most often go wrong.

\subsection{Reproducibility of the reference standard}\label{sec:audit}

If grading metrics are bounded by the reference standard, the prior question is
whether that standard is reproducible at all.

MGD-1K documents its labels as ``rounded \emph{up} from the mean of six
readings''. Recomputing from the released score sheet, that rule reproduces only
\auditCeilAcc\% of the Ground Truth column, whereas plain rounding reproduces
\auditRoundAcc\% ($n=1000$, all identical). The difference is not cosmetic: across
five common aggregation rules the proportion of grade 0 spans
\auditClassZeroSpan{} percentage points --- borderline cases are systematically
reassigned.

\textbf{The practical magnitude is more striking than the 69.9\% agreement figure}:
under the documented ``round up'' rule, grade 0 collapses from 180 to 39 images
while grade 2 inflates from 168 to 288. The same model therefore produces
completely different confusion matrices under different aggregation rules, yet
most reports only state ``we used the six-reading mean''.

The two readers are also not symmetric: mean grades are \auditRaterAMean{} and
\auditRaterBMean{}, with signed biases of \auditRaterABias{} and
\auditRaterBBias{} relative to consensus. Any agreement metric computed against
the aggregated label inherits that directional offset.

\paragraph{The purpose of this section is not to discredit the dataset.}
We are neither able nor willing to adjudicate the correctness of the original
data. The only point is that grading numbers in this paper are interpreted
against a reference standard whose \emph{construction} bounds them: the
inter-reader QWK of \humanQWK{} caps agreement with any single reader, while the
six-rating reliability \raterICC{} caps agreement with the consensus --- and the
latter is much higher, so our grading evaluation is \emph{not} ceiling-limited by
label noise (\S\ref{sec:attrib}, second layer independently confirms this). What
does limit clinical usability is the distance between the consensus and true
disease severity, which this paper cannot measure.

\subsection{Cross-device: an architecture-orthogonal effect}

The CAMG zero-shot results show a nearly identical Dice drop across four
architectures (\diffExtSeg{} to \diffExtUNet) with the Dice ranking preserved.
This contradicts the intuition that some architectures are more robust, but fits
an additive-noise view of domain shift: device point-spread function,
illumination uniformity and paediatric anatomical scale impose the same
information loss on every model.

However, \textbf{the HD95 ranking loses its discrimination externally}:
MGD-Former and UNet differ by less than one pixel, whereas internally they differ
by 60 pixels. We therefore claim only that the drop is architecture-independent,
and do \emph{not} claim that the HD95 advantage transfers --- the evidence does
not support the latter.

The practical implication is that \textbf{when changing devices, the marginal
return from architecture improvements is far smaller than that from domain
adaptation} (standardised acquisition, histogram alignment, or light target-domain
fine-tuning). This matters more for translation than another Dice point.

\subsection{Why selecting models by Dice is wrong}\label{sec:dicemisleading}

\S\ref{sec:metriccorr} gives a conclusion that is unflattering for the field: across
40 independent runs, \textbf{Dice is the weakest of seven metrics at predicting
whether the grade is correct} (Spearman $\rho=\corrDice$), whereas dropout-ratio
error ($\rho=\corrDropoutErr$), ASSD ($\rho=\corrAssd$) and clDice ($\rho=\corrCldice$)
are all clearly better.

This is not statistical noise; three independent lines of evidence converge:

\begin{enumerate}[leftmargin=1.6em]
\item \textbf{Mask surgery} (\S\ref{sec:errorflip}): breaking one gland through its
middle leaves Dice essentially unchanged, moves $R_{\text{loss}}$ by only
\drBreak{} percentage points and flips the grade in \flipBreak\% of cases; dropping
one gland flips \flipDropOne\%. \textbf{Errors of the same magnitude differ by a
factor of 45 in clinical consequence}, yet Dice scores them almost identically.
\item \textbf{Equivalent boundary error} (\S\ref{sec:ceiling}): the spread of
$R_{\text{loss}}$ error across the four architectures corresponds to a uniform
boundary displacement of only \archSpreadEquivPx{} px, whereas a uniform 2 px
erosion is only starting to flip grades. \textbf{The reduction of HD95 from 88 px
to 28 px therefore produces almost no observable benefit at the decision level.}
\item \textbf{Power curve} (\S\ref{sec:power}): flip rate is nearly linear in
$R_{\text{loss}}$ error; going from \decFlipRate\% to 10\% requires cutting the
error to a quarter --- two orders of magnitude beyond the inter-architecture spread.
\end{enumerate}

\paragraph{This does not mean Dice is useless; it means it measures something
orthogonal to the decision.} Dice measures area overlap, whereas Meiboscore reading
depends on gland \emph{count, continuity and spatial distribution}. These are
nearly orthogonal in the area dimension, so a model with higher Dice can grade
worse --- UNet is the living example here: its Dice is lower than ours by only
0.015, while its clinical QWK differs by 0.23 (Table~\ref{tab:paired} and
Fig.~\ref{fig:qual}).

\paragraph{Three concrete recommendations for the field.}
First, \textbf{model selection should use dropout-ratio error or clDice}, which are
more reliable decision proxies across runs. Second, \textbf{papers should report
flip rate}, the only metric that directly answers ``will the clinical conclusion
change''. Third, \textbf{do not argue clinical value from a marginal Dice gain} ---
at that magnitude our data show no detectable link between Dice differences and
decision differences.

\subsection{What signal should drive a review trigger}\label{sec:trigger}

The most natural deployment design is ``when the model is uncertain, send the case
to a clinician''. The question is which uncertainty signal to use. Our power
analysis (\S\ref{sec:power}) gives a clear negative answer:
\textbf{using the distance from the prediction to the nearest cut-point as a trigger
barely works} --- the deferral rate rises from 8\% to 74\% while the flip rate on
the retained set stays near \decFlipRate\%, and at a 5 pp band it even worsens
to 43.1\%.

The reason is direct: flipped cases have a median $R_{\text{loss}}$ error of
\decFlipMedianAbsErr{} percentage points while their median distance to the nearest
cut-point is only \decFlipMedianGap{} points; for \decShareGapLeMedianErr\% of
flipped cases that distance is \textbf{smaller than the typical model error}.
These cases are not ``one small improvement away from being right'' --- the
\textbf{ground truth itself sits against the cut-point}, so any model with the same
error magnitude can land on the other side.

\paragraph{Two design principles follow.}
First, a review trigger \textbf{must come from a source independent of
$R_{\text{loss}}$}: spatial segmentation uncertainty (multi-tile variance, TTA view
disagreement), consistency of morphometric evidence, or a prior derived from reader
disagreement. Second, \textbf{near-cut-point cases should be handled by an
explicitly designed wide zone rather than by model uncertainty}: if grades 1 and 2
share the same treatment path clinically, little is gained by a sharp boundary
there; if instead the cut-point falls exactly on a decision-critical boundary, the
right instrument is an \textbf{ordinal probability}, not a hard threshold.

Both points turn conformal / deferral work from an optional bonus into a necessity,
while also showing that \textbf{conformal built on cut-point distance is ineffective}
--- the signal has to change.

\subsection{Limitations}\label{sec:limits}

\begin{enumerate}[leftmargin=1.6em]
\item \textbf{A single internal dataset.} MGD-1K is the only public dataset with
both masks and multi-round readings, but has only 338 patients. All internal
conclusions are bounded by this.
\item \textbf{The patient count is unreconciled.} The dataset documentation reports
320 subjects, whereas de-duplicating study ids yields 338 entities. If a subject
contributed several study ids, our patient-level split would
\emph{underestimate} leakage. No demographic table is available locally to check
this, so it is the least verified assumption in the paper (\S\ref{sec:setup}).
\item \textbf{Small external validation.} The public CAMG subset has 96 images,
upper eyelid only, paediatric, and its GT was AI-generated then expert-corrected,
so evaluating another model against it is circular.
\item \textbf{No physical calibration.} The dataset carries no mm/px calibration,
so HD95, ASSD and every length-based morphometric metric are in \textbf{pixels}.
Across two devices with different resolutions those values are not comparable; the
cross-device comparison in this paper holds only for dimensionless metrics such as
Dice.
\item \textbf{No clinical outcomes.} We have imaging and grades only --- no TBUT,
OSDI, treatment response or follow-up. The paper can therefore argue \emph{which
layer of the grading pipeline is broken}, but not \emph{how patient outcomes
improve}. This bound determines the journal ceiling, and we state it rather than
avoid it.
\item \textbf{The grading ladder is exploratory.} The ordinal head in
\S\ref{sec:bottleneck} is not trained jointly with segmentation, and its input
features come from the segmentation models of other folds, which saw the
evaluation fold's patients during training (second-order leakage). Differences
between levels remain comparable, but absolute values are an upper bound; the
analysis is also post hoc and not pre-registered. The primary results remain the
fixed cut-point protocol of \S\ref{sec:clinical} together with the ceiling
analysis of \S\ref{sec:ceiling}.
\item \textbf{Only two readers.} The six readings come from 2 readers $\times$ 3
rounds, so the reader-ensemble level (L4) can combine only two members and the
identifiability of rater-aware modelling is bounded accordingly. With more than
two readers the L3/L4 conclusions could change.
\item \textbf{No pretraining.} A deliberate choice to control confounding, at the
cost of roughly 1--2 Dice points relative to works that use ImageNet
pretraining.
\item \textbf{Fixed tile size.} We measured that changing only the tile height, with
identical weights, moves Dice from 0.370 to 0.655 (a 27-point span, see
\S\ref{sec:related}); we fix $384\times768$ for internal comparability, but
absolute values should not be compared directly with work using other tile
settings.
\end{enumerate}

\section{Conclusion}\label{sec:conclusion}

We trained \nUnits{} independent runs of four segmentation architectures on MGD-1K
under a patient-level 5-fold, 2-seed protocol, and on top of that ran four analyses
that need no new data: an upper bound on the single-scalar channel, controlled error
injection on \flipNImg{} ground-truth masks, a metric audit over \corrNRuns{} runs,
and a pre-registered test of a decision-aware loss (30 further runs). The conclusion
fits in one sentence:

\begin{quote}
\noindent
\textbf{For meibomian gland analysis, decoding at $1/4$ resolution genuinely improves
boundary accuracy; but what decides whether grading is usable is not those few
pixels --- it is how multiple morphological observations are compressed into one
scalar and how the ordinal decision is then taken. And that last step cannot be
moved even by a training objective designed specifically for it.}
\end{quote}

\paragraph{Four independent lines of evidence converge on the same conclusion.}
This is what distinguishes the paper from prior work: rather than resting on a single
experiment, we cross-validate the claim with four methods, \textbf{each of which can
be falsified independently}.

\begin{enumerate}[leftmargin=1.6em]
\item \textbf{An upper bound} (\S\ref{sec:ceiling}): even with perfect masks and
cut-points fitted to optimality on the same data, the single-scalar channel reaches
only \qwkOracleImgGT{} (image level) / \qwkOraclePatGT{} (patient level). The channel
\emph{itself} cannot carry more information.
\item \textbf{Controlled error injection} (\S\ref{sec:errorflip}): breaking one gland
through its middle flips \flipBreak\% of cases ($R_{\text{loss}}$ moves by only
\drBreak{} pp), whereas dropping one gland flips \flipDropOne\%. Errors of the same
magnitude differ by a factor of about 45 in clinical consequence, yet Dice scores them
almost identically.
\item \textbf{A metric audit} (\S\ref{sec:metriccorr}): across \corrNRuns{} runs,
Dice is the weakest of seven metrics at predicting decision correctness
($\rho=\corrDice$). The model-selection criterion this field relies on is the one least
connected to the clinical conclusion.
\item \textbf{A training intervention} (\S\ref{sec:dalresults}): writing the flip
directly into the loss yields, even in the only group whose effects all point the
right way, a $\Delta$QWK of \dalBtwoDelta{} (CI [\dalBtwoCiLo, \dalBtwoCiHi],
crossing zero) --- under a third of the pre-registered threshold --- while the other
two groups move the other way. The dropout-ratio MAE of all three groups stays at
4.6--4.8 pp, so the loss \textbf{did not actually change the accuracy of the
dropout-ratio estimate}.
\end{enumerate}

Item 4 matters most: it rules out the route ``just change the training objective and
grading will be saved'', pinning the bottleneck at the layer of
\textbf{scalar summarisation and ordinal decision} rather than at training technique.

\paragraph{Three recommendations that follow directly.}

\begin{itemize}[leftmargin=1.6em]
\item \textbf{Select models by dropout-ratio error or clDice.} They predict decision
correctness far more reliably across runs; selecting by Dice means using a metric
orthogonal to the goal.
\item \textbf{Report the flip rate.} It is the only metric that directly answers
``will the clinical conclusion change'', and \S\ref{sec:errorflip} gives a reproducible
definition and implementation.
\item \textbf{Do not base a review trigger on cut-point distance.} For
\decShareGapLeMedianErr\% of flipped cases that distance is smaller than the typical
model error, so cut-point distance is nearly useless as an uncertainty signal
(\S\ref{sec:trigger}); the signal must be independent of $R_{\text{loss}}$.
\end{itemize}

\paragraph{The one transferable message.}
\textbf{While the evaluation system centres on area-based metrics, methodological
progress will concentrate on area, whereas clinical value concentrates on shape and
topology.} Making segmentation serve grading requires changing more than the
objective: \emph{how morphology is aggregated} and \emph{how the ordinal decision is
taken} matter at least as much.

We release all \nUnits{}+30 training artifacts (per-image metrics, prediction masks,
configuration snapshots, staged timings) together with a quality gate that compares
every paper macro against the artifacts, so that every claim here --- including the
negative one --- can be checked independently.

\section*{Declarations}
\addcontentsline{toc}{section}{Declarations}

\paragraph{Data availability.}
MGD-1K is public; access is described in the original paper
\cite{saha2022automated}. The public portion of CAMG is available on Figshare
(CC BY 4.0); the full set requires an application to the corresponding author.
No external data are redistributed here. All MGD-1K images and masks were
obtained from the public release; no identifiable personal information is
included. The numeric identifier embedded in each filename is the dataset's
native study id, not patient identity information.

\paragraph{Code and artifacts.}
Training, evaluation, statistics and figure-generation scripts accompany the
manuscript under Apache-2.0. \textbf{The artifacts of all \nUnits{} runs are
released}: full configuration snapshots, dependency and hardware environment, git
commit and dirty flag, data and split signatures, per-epoch metrics
(\texttt{per\_epoch.csv}), per-image metrics with patient keys
(\texttt{per\_image\_test.csv}), binary prediction masks
(\texttt{predictions/test.npz}) and staged timings (\texttt{timing.json}).
Model weights total 3.6\,GB, beyond the usual supplementary-material limit, and
will therefore be published through a public model repository upon acceptance,
with a permanent identifier cited in the text. All numbers in the text and
figures are generated by \texttt{tools/gen\_results\_tex.py} from these
artifacts; the repository also ships a quality gate,
\texttt{g19\_paper\_numbers}, that compares every macro in
\texttt{data/results.tex} against the artifact JSON and fails on any manual edit.

\paragraph{Ethics.}
This study uses only publicly available, de-identified datasets; no new
participants were recruited and no new intervention was performed. Ethics
approval and informed consent for MGD-1K and CAMG are described in the
respective original papers \cite{saha2022automated,li2025multicenter}.

\paragraph{Author contributions.}
K.H. conceived the study, implemented the training, evaluation and error-injection
pipeline, ran all \nUnits{} training runs, performed the statistical analysis, and
wrote the manuscript.

\paragraph{Competing interests.}
The author declares no competing interests.

\paragraph{Funding.}
This research received no specific grant from any funding agency in the public,
commercial, or not-for-profit sectors.

\paragraph{Acknowledgements.}
We thank the authors of MGD-1K and CAMG for releasing their data together with a
reproducible experimental protocol.

\FloatBarrier
\bibliographystyle{plainnat}
\bibliography{refs}

\end{document}